\documentclass[10pt,twocolumn,letterpaper]{article}
\usepackage[pagenumbers]{cvpr}
\usepackage{iftex}
\ifXeTeX
  \usepackage{fontspec}
\else
  \usepackage[T1]{fontenc}
\fi
\usepackage{multirow,makecell,array}
\usepackage{bm,microtype,placeins}
\newcommand{\method}{CoMAS}

\definecolor{cvprblue}{rgb}{0.21,0.49,0.74}
\usepackage[pagebackref,breaklinks,colorlinks,allcolors=cvprblue]{hyperref}

\definecolor{bestred}{RGB}{210,40,40}
\definecolor{secondblue}{RGB}{30,70,210}
\newcommand{\best}[1]{{\color{bestred}\textbf{#1}}}
\newcommand{\second}[1]{{\color{secondblue}\textbf{#1}}}
\newcommand{\pair}[2]{#1\,/\,#2}
\newcommand{\nd}{--}

\def\confName{CVPR}
\def\confYear{2027}
\title{When Visual Adaptation Erodes Text Anchors:\\Cross-Model Anchor Sharing for Zero-Shot Anomaly Detection}
\author{
  Wenyang Liu\textsuperscript{1}\quad Yuanming Zhang\textsuperscript{1}\quad Tianyi Liu\textsuperscript{1}\quad Kejun Wu\textsuperscript{2}\quad Adams Wai-Kin Kong\textsuperscript{1}\\[4pt]
  \normalsize\textsuperscript{1}Nanyang Technological University, Singapore\\
  \normalsize\textsuperscript{2}Huazhong University of Science and Technology, Wuhan, China\\[2pt]
  \small\href{mailto:wenyang001@e.ntu.edu.sg}{wenyang001@e.ntu.edu.sg}\quad \href{mailto:adamskong@ntu.edu.sg}{adamskong@ntu.edu.sg}
}

\makeatletter
\patchcmd{\@maketitle}{\vskip .375in}{\vskip 14pt}{}{}
\patchcmd{\@maketitle}{\vspace*{24pt}}{\vspace*{14pt}}{}{}
\patchcmd{\@maketitle}{\vspace*{12pt}}{\vspace*{4pt}}{}{}
\makeatother
\begin{document}
\maketitle

\begin{abstract}
Zero-shot anomaly detection (ZSAD) aims to detect anomalies in unseen categories without target-domain training. CLIP-based methods learn normal and abnormal text anchors, while recent approaches also adapt visual features. We find that visual adaptation changes how these anchors evolve: they continue to move, but their separation barely grows, unlike in prompt-only learning. We call this phenomenon \textbf{anchor erosion}. We propose CoMAS, a Cross-Model Anchor Sharing framework in which two complementary decoders share one pair of text anchors. In Shared-Anchor Co-Reading, a lightweight structural decoder on frozen DINO features reads the same anchors as the adapted CLIP decoder, so that both decoders score patches against a common normal–abnormal reference and both pixel-level losses train the anchors, which keep separating despite visual adaptation. On the CLIP branch, a DINO-Guided Adapter injects structural context into the adapted features, while Cross-Model Residual Generation corrects their normal bias through a bounded, patch-specific visual residual. The two maps are fused into the final anomaly map. Across 15 industrial and medical datasets, CoMAS achieves the best image-level AUROC on all nine detection benchmarks and the best PRO on 11 of 12 localization benchmarks among the compared CLIP-based methods. Controlled comparisons with the same encoders show that shared-anchor learning improves cross-domain transfer beyond simply adding a second encoder or increasing anchor separation.
The code will be available at \href{https://github.com/wenyang001/CoMAS}{https://github.com/wenyang001/CoMAS}.
\end{abstract}

\begin{figure}[!t]
    \centering
    \includegraphics[width=\linewidth]{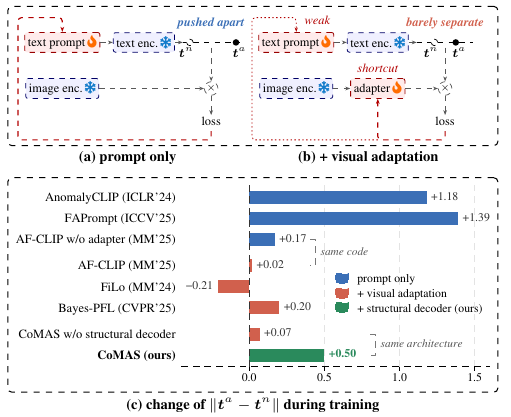}
    \caption{\textbf{Anchor erosion.} (a) With prompt-only learning, supervision pushes the text anchors apart.
(b) The visual adapter provides a shortcut for fitting the source; the anchors receive a weaker gradient (dashed) and
barely separate. (c) Change in anchor separation during training. Brackets mark controlled comparisons: removing the adapter from AF-CLIP, or adding our shared
structural decoder to a visually adapted model, increases the separation.}
    \label{fig:motivation}
    \vspace{-6pt}%
\end{figure}

\section{Introduction}
\label{sec:introduction}

Anomaly detection is central to industrial inspection and medical imaging.
Conventional methods~\cite{zavrtanik2021draem,roth2022towards,liu2023simplenet}
learn normal patterns from images of each target category and therefore
require target data. Zero-shot anomaly detection (ZSAD) removes this
requirement and detects anomalies in unseen categories. With its transferable
vision-language representations, CLIP~\cite{radford2021learning} has become
the foundation of most ZSAD methods. Normal and abnormal descriptions are
encoded into two \emph{text anchors}, and each image patch is scored by its
projection onto their difference. Since handcrafted descriptions are
sensitive to wording, most methods learn them as
prompts~\cite{zhou2024anomalyclip,cao2024adaclip,zhu2025fine}
(Fig.~\ref{fig:motivation}(a)). CLIP, however, is pretrained to align whole
images with captions, leaving its patch features without explicit
patch-level text alignment. Recent methods therefore also adapt the visual
features~\cite{fang2025af,hu2026fb,gu2024filo,ma2025aa,qu2025bayesian}, often jointly with learnable prompts (Fig.~\ref{fig:motivation}(b)).

How visual adaptation affects text-anchor learning has received little
attention. In Fig.~\ref{fig:motivation}(c),
the anchor separation $\|\bm t^a-\bm t^n\|$ grows substantially in
prompt-only methods~\cite{zhou2024anomalyclip,zhu2025fine} but changes little, or even decreases, under visual adaptation~\cite{fang2025af,gu2024filo,qu2025bayesian}.
We call this phenomenon \emph{anchor erosion}. A controlled comparison in Fig.~\ref{fig:motivation}(c) further supports this observation: without its visual
adapter, AF-CLIP~\cite{fang2025af} triples its separation, whereas with
the adapter the separation barely changes. When the anchors erode, the
normal--abnormal contrast is carried mainly by the adapted visual
features, which are fitted to the source categories. 
Since patches across images and categories are scored against the same text anchors, their limited separation raises a question: how can these anchors receive discriminative patch-level supervision while the visual features are adapted?

A straightforward approach is to enforce anchor separation explicitly,
as FB-CLIP~\cite{hu2026fb} does with a margin loss. Such a constraint
pushes the anchors apart but does not introduce new patch-level evidence
to train them. We instead draw complementary evidence from frozen DINO
features~\cite{caron2021emerging,simeoni2025dinov3}, which capture local
structure beyond CLIP's semantic representations. A lightweight
\emph{structural decoder} scores these features against the same text
anchors as the adapted CLIP decoder. Sharing the anchors serves two
roles: both decoders measure the same normal--abnormal contrast,
and their pixel-level losses jointly train the anchors through
complementary visual evidence. The structural decoder is kept
lightweight to limit source-specific fitting and preserve the
transferability of the frozen DINO features.

Our controlled experiments distinguish these two roles
(Table~\ref{tab:constraints}). Sharing itself is essential:
with separate prompts but the same encoders and modules,
PRO on TN3K drops by $5.6$ points, despite comparable
structural-map accuracy. The shared scoring reference
accounts for most of the localization gain, even when
the structural loss does not update the anchors.
Joint training provides further gains, particularly in
image-level detection, while also increasing anchor
separation. Fig.~\ref{fig:motivation}(c) further shows
that introducing the shared structural decoder increases
separation despite continued visual adaptation.
Directly imposing separation does not reproduce these
gains, showing that the benefit of anchor sharing
extends beyond separation alone.

We implement this design in \method{} (Cross-Model Anchor
Sharing), built around Shared-Anchor Co-Reading (SACR).
Unlike existing DINO-based
methods~\cite{fu2026ssvp,salehi2025crane,yuan2026ad,aqeel2026anomaly},
which fuse DINO features with CLIP or match them to
text independently, \method{} uses DINO as a separately
supervised decoder that reads the shared text anchors.
On the CLIP branch, a DINO-Guided Adapter (DGA)
injects structural context into the adapted features,
while Cross-Model Residual Generation (CMRG) corrects
their normality bias through a bounded, patch-specific
residual. Structure-Guided Region Completion (SRC)
refines the fused anomaly map along DINO structure.
Across 15 industrial and medical datasets, \method{}
achieves the highest image-level AUROC on all nine
detection benchmarks and the highest PRO on 11 of 12
localization benchmarks among the compared CLIP-based
methods. Our contributions are as follows:

\begin{itemize}
    \item We reveal \emph{anchor erosion} in CLIP-based ZSAD: under visual adaptation, the anchor separation barely grows, while the signal that trains them weakens and its patch-specific part remains small.
  \item We propose \method{}, in which a semantic decoder on
    adapted CLIP features and a lightweight structural decoder
    on frozen DINO features score against and jointly train
    shared text anchors, complemented by a bounded
    cross-model visual residual.
    \item Controlled comparisons with separate prompts, frozen
    anchors, and separation-matched alternatives demonstrate
    that shared, text-derived anchors improve transfer beyond
    increasing separation alone. \method{} outperforms
    the compared CLIP-based methods across 15 industrial
    and medical datasets.
\end{itemize}

\section{Related Work}
\label{sec:related}

\subsection{Unsupervised Anomaly Detection}
\label{sec:related_uad}
Unsupervised anomaly detection learns normal patterns from target-category images.
Reconstruction-based methods detect deviations through reconstruction errors or
discriminative embeddings~\cite{zavrtanik2021draem,he2024diad}.
Embedding-based methods model pretrained patch features using Gaussian
distributions~\cite{defard2021padim}, normalizing flows~\cite{gudovskiy2022cflow},
or memory banks~\cite{roth2022towards}.
Distillation-based methods measure discrepancies between pretrained teachers
and students trained on normal data~\cite{wang2021student,deng2022anomaly,batzner2024efficientad},
while others learn from synthetic anomalies~\cite{li2021cutpaste,liu2023simplenet}.
Unified models such as UniAD~\cite{you2022unified} share one network across categories.
However, these methods still require target-category training data.

\subsection{Zero-Shot Anomaly Detection}
\label{sec:related_zsad}

Zero-shot anomaly detection (ZSAD) removes this requirement. CLIP-based methods compare visual features with normal
and abnormal text descriptions. 
WinCLIP~\cite{jeong2023winclip} uses window features and text prompts, and
APRIL-GAN~\cite{chen2023april} reads intermediate CLIP features for finer localization.
AnomalyCLIP~\cite{zhou2024anomalyclip} learns object-agnostic prompts, AdaCLIP~\cite{cao2024adaclip} combines static
and image-dependent prompts, and FAPrompt~\cite{zhu2025fine} learns fine-grained abnormality prompts.
Bayes-PFL~\cite{qu2025bayesian} models image-specific and image-agnostic prompt distributions to represent diverse
normal and abnormal appearances, and refines patch features with residual cross-modal attention.
For fine-grained localization, other methods adapt visual features and their interaction with text.
VCP-CLIP~\cite{qu2024vcp} conditions text prompts and embeddings on visual context, while
FiLo~\cite{gu2024filo} combines fine-grained descriptions with a learned localization decoder.
AF-CLIP~\cite{fang2025af} adapts multi-scale patch features to improve their alignment with normal and abnormal text
representations.
AA-CLIP~\cite{ma2025aa} first separates normal and abnormal
text anchors before aligning visual features, while
FB-CLIP~\cite{hu2026fb} disentangles foreground and
background and regularizes the anchors with a margin loss.
None of these methods examines how visual adaptation affects
supervision of the text anchors. We study this effect and
introduce a structural decoder to read and jointly train
the anchors with the CLIP decoder.

\subsection{Vision Foundation Models for ZSAD}
\label{sec:related_dino}

Self-supervised vision foundation models such as DINO capture local appearance and structure without image--text
supervision~\cite{caron2021emerging,simeoni2025dinov3}. AnomalyVFM~\cite{fuvcka2026anomalyvfm} adapts vision foundation
models using synthetic anomalies and low-rank adapters. Other methods combine DINO with CLIP's text encoder:
AD-DINOv3~\cite{yuan2026ad} aligns DINOv3 features with text embeddings and calibrates anomaly responses, while
AVA-DINO~\cite{aqeel2026anomaly} uses separate normal and anomaly adapters under text-guided routing.
Methods retaining both image encoders exploit their complementary representations.
SSVP~\cite{fu2026ssvp} fuses CLIP and DINO features to generate vision-conditioned prompts, while
Crane+~\cite{salehi2025crane} refines CLIP attention using DINO patch similarities.
Unlike these methods, which use DINO primarily as a feature source, \method{} employs a separately supervised
structural decoder on frozen DINO features to read and jointly train text anchors shared with the CLIP decoder.

\begingroup
\setlength{\abovedisplayskip}{7pt plus 2pt minus 2pt}
\setlength{\belowdisplayskip}{7pt plus 2pt minus 2pt}
\setlength{\abovedisplayshortskip}{0pt plus 2pt}
\setlength{\belowdisplayshortskip}{5pt plus 2pt minus 2pt}
\section{Method}
\label{sec:method}

\subsection{Preliminaries and Anchor Erosion}
\label{sec:anchors}

A learnable prompt is encoded by the frozen CLIP text encoder into the $\ell_2$-normalized anchors
$\bm T=\{\bm t^n,\bm t^a\}$, and a unit visual feature $\bm q$ is scored by its projection onto their difference,
\begin{equation}
\cos(\bm q,\bm t^a)-\cos(\bm q,\bm t^n)
=\langle\bm q,\bm a\rangle,\qquad
\bm a=\bm t^a-\bm t^n.
\label{eq:shared_axis}
\end{equation}
We call $m=\langle\bm q,\bm a\rangle/\tau$ the anomaly logit of $\bm q$, with a fixed temperature $\tau$.
This logit depends on the text anchors only through their difference $\bm a$.

To understand anchor erosion (Fig.~\ref{fig:motivation}), we examine the training signal of the anchors. For a pixel
loss $\mathcal L=\sum_i\ell(m_i,y_i)$ on these logits,
\begin{equation}
\frac{\partial\mathcal L}{\partial\bm q_i}
=\frac{\ell'_i}{\tau}\,\bm a,
\qquad
\frac{\partial\mathcal L}{\partial\bm a}
=\frac{1}{\tau}\sum_i\ell'_i\,\bm q_i,
\label{eq:shortcut_gradients}
\end{equation}
\begin{figure}[t]
\centering
\includegraphics[width=\linewidth]{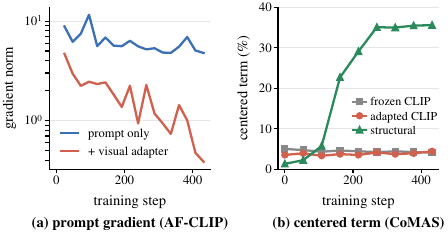}
\vspace{-18pt}%
\caption{\textbf{Training signals associated with anchor erosion.} (a) Norm of the pixel-loss gradient at the prompt of AF-CLIP (official
code), trained with or without its visual adapter. (b) $\|\sum_i\ell'_i(\bm q_i-\bar{\bm q})\|/\sum_i|\ell'_i|$
for the features in \method{} during training, under our pixel loss, averaged over anomalous MVTec images.}
\label{fig:gradient}
\vspace{-18pt}%
\end{figure}%
\begin{figure*}[!t]
\centering
\includegraphics[width=\textwidth]{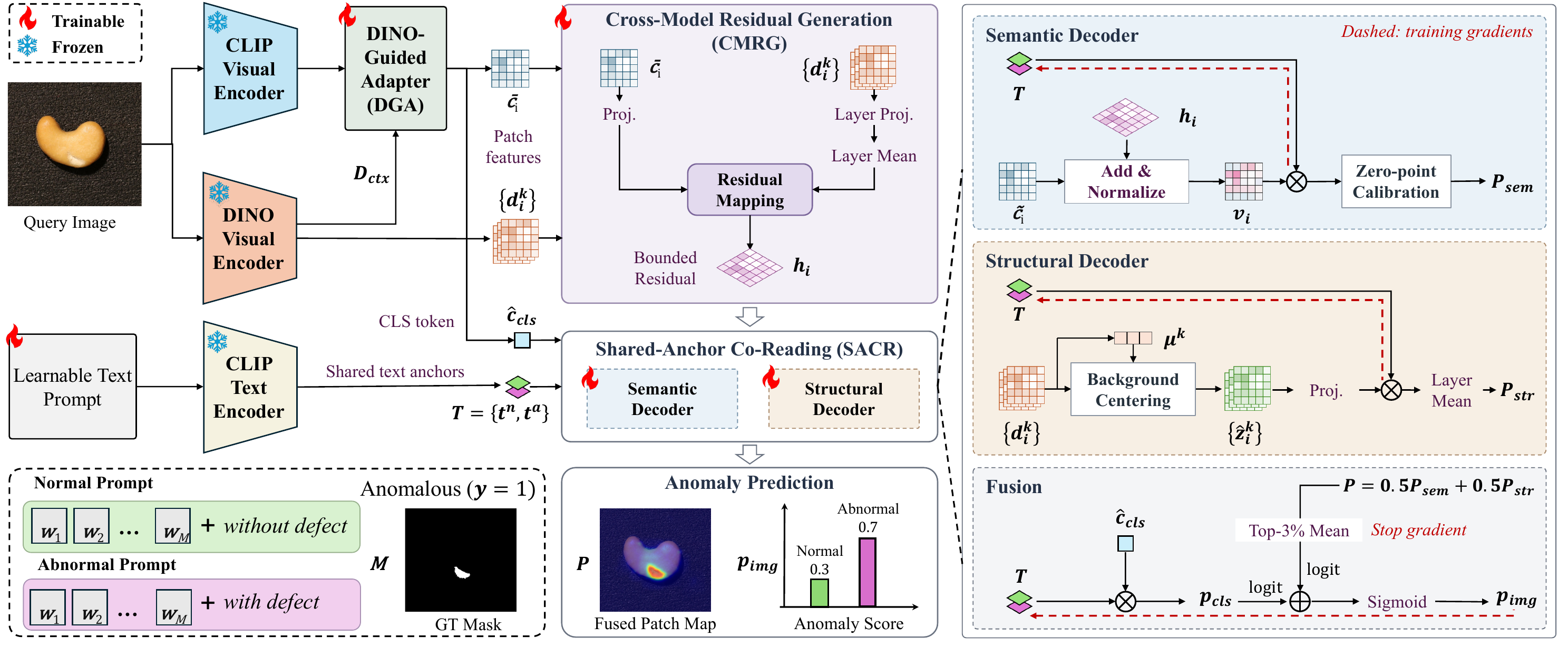}
\vspace{-16pt}%
\caption{Overview of \method{}. A semantic decoder on CLIP features, adapted by DGA and corrected by the bounded
cross-model residual of CMRG, and a structural decoder on frozen DINO features read the same learnable text anchors
$\bm T$ (SACR). Red dashed arrows mark the training gradients that reach $\bm T$. The losses of both decoders and the
image loss train this one shared pair of anchors. The fusion averages the two maps for localization and combines the
pooled map with the class-token score for detection.}
\label{fig:overview}
\vspace{-10pt}%
\end{figure*}
\unskip where $\ell'_i=\partial\ell/\partial m_i$. Each patch feature receives its own gradient, whereas the anchors receive
one vector aggregated over all patches, which reaches the prompt through the text encoder. Splitting this vector at the
image mean feature $\bar{\bm q}$,
$\sum_i\ell'_i\bm q_i=(\sum_i\ell'_i)\,\bar{\bm q}+\sum_i\ell'_i(\bm q_i-\bar{\bm q})$, separates two parts. The first
moves $\bm a$ along $\bar{\bm q}$ and changes the logit difference of two patches only in proportion to
$\langle\bm q_i-\bm q_j,\bar{\bm q}\rangle$. Since the patch features of an image lie close to their mean, its effect is
largely an offset shared by the image. The second, centered term weights each deviation $\bm q_i-\bar{\bm q}$ by its
error and thus carries the patch-specific evidence of the image. Eq.~\eqref{eq:shortcut_gradients} describes the
signal at the anchors; the prompt receives it through the Jacobian of the frozen text encoder, so we also measure the
gradient at the prompt itself (Fig.~\ref{fig:gradient}(a) and supplementary material).

Fig.~\ref{fig:gradient} measures this signal on MVTec. With prompts alone, all supervision acts through the anchors. A
visual adapter provides another way to fit the source data, and the anchors then receive less signal: in AF-CLIP, the
gradient at the prompt becomes two to twelve times smaller once the adapter is trained, and the gap widens as training
proceeds (Fig.~\ref{fig:gradient}(a)).
The patch-specific part is also small on CLIP features. When we apply our training pixel loss
(Sec.~\ref{sec:training_inference}) to the logits of each feature set in \method{}, the norm of the centered term is only about $4\%$
of $\sum_i|\ell'_i|$, for frozen and adapted features alike (Fig.~\ref{fig:gradient}(b)). Under visual adaptation, the
anchors thus receive a weaker signal with little patch-specific evidence, consistent with their limited separation
(Fig.~\ref{fig:motivation}). A lightweight decoder on frozen DINO features,
in contrast, raises this ratio to $36\%$ once
trained. Its standalone map also retains
discriminative power on unseen datasets,
achieving patch AUROC scores of $95.6$ on
VisA and $81.5$ on TN3K
(Table~\ref{tab:constraints}).
We therefore let this decoder read the shared
anchors, providing an additional source of
patch-specific training signals.

\vspace{2pt}
\textbf{Overview.}
As shown in Fig.~\ref{fig:overview}, \method{} introduces
Shared-Anchor Co-Reading (SACR), in which a semantic decoder
on adapted CLIP features and a structural decoder on frozen
DINO features score against and jointly train the same text
anchors. A DINO-Guided Adapter (DGA) injects structural
context into CLIP features, Cross-Model Residual Generation
(CMRG) adds a bounded visual residual before semantic
scoring, and Structure-Guided Region Completion (SRC)
refines the fused anomaly map at inference.
\subsection{DINO-Guided Adapter (DGA)}
\label{sec:dga}

The frozen CLIP and DINO encoders extract patch features $\bm c_i^k$ and $\bm d_i^k$ on a common grid from a set of
layers $\mathcal K$, where $i$ indexes the patch locations. As in prior work~\cite{fang2025af}, CLIP patches are
aggregated with Gaussian weights at several scales $r\in\mathcal R$. The resulting sequence $\bm U^{k,r}$, with the
class token, is processed by one adapter shared across layers and scales. Its self-attention gives tokens
$\bm x_i^{k,r}$, the rows of $\bm X^{k,r}$, into which DGA injects DINO structural context through gated cross-attention
with CLIP tokens as queries:
\begin{gather}
\bm X^{k,r}=\bm U^{k,r}+\operatorname{SA}\big(\operatorname{LN}(\bm U^{k,r})\big),
\label{eq:dga_self_attention}\\
\eta_i^{k,r}
=\sigma\!\left(f_g\!\left(
[\operatorname{LN}(\bm x_i^{k,r});
\operatorname{LN}(\bm d_{{\rm ctx},i})]\right)\right),
\label{eq:dino_context_gate}\\
\bm c_{{\rm attn},i}^{k,r}
=\bm x_i^{k,r}
+\eta_i^{k,r}\operatorname{CA}(\bm x_i^{k,r},\bm D_{\rm ctx},\bm D_{\rm ctx}),
\label{eq:dino_guided_cross_attention}
\end{gather}
where $\bm D_{\rm ctx}$, with rows $\bm d_{{\rm ctx},i}$, averages the deepest DINO layers $\mathcal K_{\rm ctx}$, $f_g$ is a linear map,
$\operatorname{SA}$ and $\operatorname{CA}$ are multi-head self- and cross-attention, $\operatorname{LN}$ is layer
normalization, and $\sigma$ is the sigmoid. The gate controls the contribution of DINO
context at each patch. After a feed-forward block, CLIP's frozen projection maps the adapted tokens into the joint space,
giving $\hat{\bm c}_i^{k,r}$ and $\hat{\bm c}_{\rm cls}^{k,r}$, and the patch features are averaged over layers and
scales:
\begin{equation}
\tilde{\bm c}_i=\operatorname{norm}\Big(\frac{1}{|\mathcal K||\mathcal R|}
\sum_{k\in\mathcal K}\sum_{r\in\mathcal R}
\operatorname{norm}(\hat{\bm c}_i^{k,r})\Big),
\label{eq:clip_feature_aggregation}
\end{equation}
where $\operatorname{norm}$ denotes $\ell_2$-normalization.

\subsection{Cross-Model Residual Generation (CMRG)}
\label{sec:cmrg}

The anomaly logit $\langle\bm q,\bm a\rangle/\tau$ has no explicit
bias term. Without CMRG, the visual adapter tends to shift patch
logits towards the normal class to fit predominantly normal training
patches (Sec.~\ref{sec:exp_analysis}). A scalar offset, however,
cannot distinguish patches with similar anomaly scores.
CMRG instead predicts a bounded, patch-specific visual residual
from both encoders, allowing different corrections for normal
and defective patches with similar initial logits
(Fig.~\ref{fig:cmrg}).

Projections $\psi_d^{(k)}$ and $\psi_c$, each composed of layer normalization, a linear layer, and
$\ell_2$-normalization, map the two representations into a common space, where the cue is
\begin{equation}
\bm e_i
=\frac{1}{|\mathcal K|}\sum_{k\in\mathcal K}
\psi_d^{(k)}(\bm d_i^k)-\psi_c(\bar{\bm c}_i).
\label{eq:cross_model_discrepancy}
\end{equation}
Subtracting the projected CLIP feature makes the cue depend on the discrepancy between the two encoders
(Sec.~\ref{sec:exp_analysis}). The cue is mapped to a unit direction in the CLIP joint space and given a fixed
length $\beta$,
\begin{equation}
\bm h_i=\beta\,\operatorname{norm}\Big(\bm W_h\operatorname{norm}\big(\bm W_\delta\operatorname{GELU}(\bm e_i)\big)\Big).
\label{eq:residual_vector}
\end{equation}
Here $\bm W_\delta$ maps the cue into the joint space, and $\bm W_h$, initialized to the identity, refines the
direction there. Only the direction of the residual is learned. Its length $\beta=0.15$ is fixed, well below that of the unit feature
it is added to.

\subsection{Shared-Anchor Co-Reading (SACR)}
\label{sec:sharing}
In SACR, semantic and structural decoders on adapted CLIP and frozen DINO features share and jointly train the anchors $\bm T$. The semantic decoder fits the source through visual adaptation, a residual, and per-image calibration, with limited anchor separation. The structural decoder uses a lightweight projection without separate anchors or an intercept, providing additional supervision to the shared anchors.

\vspace{2pt}
\noindent\textbf{Semantic decoder.}
The semantic decoder adds the visual residual to the adapted CLIP feature and scores the result against the shared
anchors,
\begin{equation}
\bm v_i=\operatorname{norm}(\tilde{\bm c}_i+\bm h_i),\qquad
m_{c,i}=\langle\bm v_i,\bm a\rangle/\tau.
\label{eq:clip_visual_adjustment}
\end{equation}
Since $\beta$ is small and $\bm h_i$ is nearly orthogonal to $\tilde{\bm c}_i$ (supplementary material), a first-order
approximation gives $\langle\bm v_i,\bm a\rangle\approx\langle\tilde{\bm c}_i,\bm a\rangle+\langle\bm h_i,\bm a\rangle$.
The residual thus provides a bounded, patch-specific correction to the anomaly logit. To remove the image-dependent baseline, we then apply \textit{zero-point calibration}, which subtracts a per-image zero point $b$ estimated from low-scoring patches as candidate normal references,
\begin{equation}
P_{\rm sem}(i)=\big[\sigma(m_{c,i})-b\big]_+,
\label{eq:clip_prediction}
\end{equation}
where $[x]_+=\max(x,0)$ and $b$ is the mean of $\sigma(m_{c,j})$ over
$\Omega=\{j:m_{c,j}\le\operatorname{median}_l m_{c,l}\}$. Assuming normal patches dominate the image, the
lower-scoring half provides a reference for the normal response. As a constant per image, $b$ preserves patch rankings
except for ties introduced by clipping. The structural map is fused without this calibration. Unlike the zero point,
the residual $\bm h_i$ allows different corrections for patches with similar initial scores.

\begin{table*}[t]
\centering
\caption{Zero-shot results on industrial and medical benchmarks (\%). Image level: AUROC/AP, pixel level: AUROC/PRO.
\textcolor{bestred}{\textbf{Red}} and \textcolor{secondblue}{\textbf{blue}}: best and second best. --: not
reported.}
\label{tab:main_results}
\vspace{-6pt}%

\fontsize{7}{8}\selectfont
\setlength{\tabcolsep}{1.2pt}
\renewcommand{\arraystretch}{1.05}
\renewcommand{\pair}[2]{#1/#2}

\begin{tabular*}{\textwidth}{@{\extracolsep{\fill}}c c l c c c c c c c c c @{}}
\toprule
& Metric & Dataset
& \makecell{AdaCLIP~\citep{cao2024adaclip}\\ECCV'24}
& \makecell{AnomalyCLIP~\citep{zhou2024anomalyclip}\\ICLR'24}
& \makecell{TPS~\citep{ma2025aligning}\\AAAI'25}
& \makecell{Bayes-PFL~\citep{qu2025bayesian}\\CVPR'25}
& \makecell{FAPrompt~\citep{zhu2025fine}\\ICCV'25}
& \makecell{AF-CLIP~\citep{fang2025af}\\MM'25}
& \makecell{DA-CLIP~\citep{liu2026clip}\\CVPR'26}
& \makecell{FB-CLIP~\citep{hu2026fb}\\CVPR'26}
& \textbf{\makecell{\method\\(Ours)}}
\\
\midrule
\multirow{12}{*}{\rotatebox[origin=c]{90}{\textbf{Industrial}}} & \multirow{6}{*}{\makecell[c]{image-level\\AUROC/AP}} & MVTec
& \pair{92.1}{96.7}
& \pair{91.5}{96.2}
& \pair{89.5}{95.1}
& \pair{92.3}{96.7}
& \pair{91.9}{95.7}
& \pair{\second{92.9}}{\second{96.8}}
& \pair{91.9}{96.2}
& \pair{92.4}{96.6}
& \pair{\best{93.9}}{\best{97.0}}
\\
 &  & VisA
& \pair{86.3}{89.2}
& \pair{82.1}{85.4}
& \pair{83.4}{85.7}
& \pair{84.6}{82.2}
& \pair{84.6}{86.8}
& \pair{88.5}{90.0}
& \pair{88.5}{90.4}
& \pair{\second{89.5}}{\second{90.7}}
& \pair{\best{90.5}}{\best{91.9}}
\\
 &  & MPDD
& \pair{76.8}{\nd}
& \pair{77.0}{82.0}
& \pair{73.4}{74.7}
& \pair{76.3}{77.7}
& \pair{\second{80.1}}{83.9}
& \pair{75.8}{81.6}
& \pair{76.0}{82.8}
& \pair{79.1}{\second{86.2}}
& \pair{\best{83.8}}{\best{89.8}}
\\
 &  & BTAD
& \pair{92.4}{\second{96.2}}
& \pair{88.3}{87.3}
& \pair{88.2}{90.0}
& \pair{90.5}{89.1}
& \pair{92.2}{92.5}
& \pair{\second{94.3}}{95.2}
& \pair{93.8}{95.2}
& \pair{93.2}{\best{96.4}}
& \pair{\best{94.7}}{95.8}
\\
 &  & DAGM
& \pair{98.3}{93.7}
& \pair{97.5}{92.3}
& \pair{\nd}{\nd}
& \pair{97.7}{92.0}
& \pair{98.8}{95.3}
& \pair{98.7}{94.6}
& \pair{\nd}{\nd}
& \pair{\second{99.0}}{\second{96.5}}
& \pair{\best{99.2}}{\best{96.7}}
\\
 &  & DTD
& \pair{97.0}{99.0}
& \pair{93.5}{97.0}
& \pair{93.4}{96.7}
& \pair{95.3}{98.2}
& \pair{96.2}{98.1}
& \pair{\second{97.9}}{\second{99.1}}
& \pair{97.0}{98.9}
& \pair{\second{97.9}}{\second{99.1}}
& \pair{\best{98.6}}{\best{99.4}}
\\
\cmidrule(lr){2-12}
 & \multirow{6}{*}{\makecell[c]{pixel-level\\AUROC/PRO}} & MVTec
& \pair{86.3}{20.0}
& \pair{91.1}{81.4}
& \pair{86.6}{74.8}
& \pair{91.8}{\second{87.4}}
& \pair{90.6}{83.3}
& \pair{\best{92.3}}{85.7}
& \pair{91.2}{87.3}
& \pair{\second{91.9}}{85.7}
& \pair{91.2}{\best{88.1}}
\\
 &  & VisA
& \pair{95.8}{60.0}
& \pair{95.5}{87.0}
& \pair{94.4}{89.3}
& \pair{95.5}{89.6}
& \pair{95.9}{87.7}
& \pair{96.2}{88.7}
& \pair{95.5}{\second{91.7}}
& \pair{\second{96.3}}{91.4}
& \pair{\best{96.7}}{\best{92.3}}
\\
 &  & MPDD
& \pair{96.1}{\nd}
& \pair{96.5}{87.0}
& \pair{\second{97.2}}{90.8}
& \pair{97.1}{\second{91.1}}
& \pair{96.5}{87.9}
& \pair{96.6}{90.2}
& \pair{\best{97.3}}{\best{92.7}}
& \pair{96.9}{\second{91.1}}
& \pair{96.2}{89.9}
\\
 &  & BTAD
& \pair{94.0}{33.8}
& \pair{94.2}{74.8}
& \pair{92.2}{76.6}
& \pair{92.3}{78.7}
& \pair{95.6}{75.1}
& \pair{94.4}{78.3}
& \pair{94.0}{\second{82.6}}
& \pair{\second{95.8}}{80.0}
& \pair{\best{97.8}}{\best{86.6}}
\\
 &  & DAGM
& \pair{94.5}{53.8}
& \pair{95.6}{91.0}
& \pair{\nd}{\nd}
& \pair{95.1}{91.0}
& \pair{\second{98.2}}{\second{95.0}}
& \pair{97.1}{93.1}
& \pair{\nd}{\nd}
& \pair{97.3}{94.1}
& \pair{\best{99.2}}{\best{97.3}}
\\
 &  & DTD
& \pair{98.5}{72.9}
& \pair{97.9}{92.3}
& \pair{97.9}{93.4}
& \pair{98.2}{94.6}
& \pair{98.3}{93.3}
& \pair{\second{98.6}}{93.8}
& \pair{\second{98.6}}{\second{95.8}}
& \pair{98.3}{92.6}
& \pair{\best{99.4}}{\best{97.9}}
\\
\midrule
\multirow{9}{*}{\rotatebox[origin=c]{90}{\textbf{Medical}}} & \multirow{3}{*}{\makecell[c]{image-level\\AUROC/AP}} & HeadCT
& \pair{91.4}{\nd}
& \pair{93.4}{91.6}
& \pair{92.3}{91.8}
& \pair{88.3}{87.6}
& \pair{\second{94.4}}{91.1}
& \pair{91.2}{91.1}
& \pair{92.6}{91.9}
& \pair{93.4}{\second{93.9}}
& \pair{\best{94.8}}{\best{95.3}}
\\
 &  & BrainMRI
& \pair{80.6}{84.4}
& \pair{90.3}{92.3}
& \pair{92.4}{93.8}
& \pair{91.1}{91.4}
& \pair{89.3}{95.4}
& \pair{\second{95.2}}{96.3}
& \pair{93.2}{94.5}
& \pair{95.1}{\second{96.6}}
& \pair{\best{97.2}}{\best{98.9}}
\\
 &  & Br35H
& \pair{86.5}{86.3}
& \pair{94.6}{94.7}
& \pair{96.2}{96.1}
& \pair{94.0}{93.0}
& \pair{\second{97.4}}{96.7}
& \pair{96.7}{96.4}
& \pair{96.6}{96.5}
& \pair{97.1}{\second{97.4}}
& \pair{\best{97.8}}{\best{97.9}}
\\
\cmidrule(lr){2-12}
 & \multirow{6}{*}{\makecell[c]{pixel-level\\AUROC/PRO}} & ISIC
& \pair{89.3}{\nd}
& \pair{89.7}{78.4}
& \pair{89.8}{80.8}
& \pair{89.7}{84.8}
& \pair{87.0}{76.7}
& \pair{\best{94.8}}{\second{89.6}}
& \pair{90.6}{83.9}
& \pair{\second{93.9}}{87.7}
& \pair{93.4}{\best{90.2}}
\\
 &  & ClinicDB
& \pair{81.6}{54.0}
& \pair{82.9}{67.8}
& \pair{86.0}{71.5}
& \pair{84.8}{66.9}
& \pair{84.5}{70.3}
& \pair{87.1}{70.0}
& \pair{85.5}{71.1}
& \pair{\second{87.2}}{\second{73.5}}
& \pair{\best{89.9}}{\best{76.5}}
\\
 &  & ColonDB
& \pair{79.3}{49.1}
& \pair{81.9}{71.3}
& \pair{\nd}{\nd}
& \pair{82.2}{69.9}
& \pair{83.9}{73.9}
& \pair{83.2}{67.9}
& \pair{\nd}{\nd}
& \pair{\second{84.2}}{\second{74.4}}
& \pair{\best{85.1}}{\best{75.7}}
\\
 &  & Kvasir
& \pair{77.5}{41.3}
& \pair{78.9}{45.6}
& \pair{\nd}{\nd}
& \pair{81.6}{49.8}
& \pair{79.3}{45.9}
& \pair{84.5}{\second{57.5}}
& \pair{\nd}{\nd}
& \pair{\second{85.0}}{47.8}
& \pair{\best{87.6}}{\best{64.9}}
\\
 &  & Endo
& \pair{\nd}{\nd}
& \pair{84.1}{63.6}
& \pair{\nd}{\nd}
& \pair{85.0}{63.9}
& \pair{84.7}{65.5}
& \pair{\second{88.3}}{70.3}
& \pair{\nd}{\nd}
& \pair{87.6}{\second{70.4}}
& \pair{\best{90.3}}{\best{77.2}}
\\
 &  & TN3K
& \pair{77.2}{\nd}
& \pair{81.5}{50.4}
& \pair{80.2}{47.9}
& \pair{78.6}{49.1}
& \pair{\second{83.2}}{51.4}
& \pair{80.3}{\second{65.1}}
& \pair{\nd}{\nd}
& \pair{79.0}{46.8}
& \pair{\best{84.5}}{\best{71.3}}
\\
\bottomrule
\end{tabular*}
\vspace{-4pt}%
\end{table*}

\begin{table}[t]
\centering
\includegraphics[width=\linewidth]{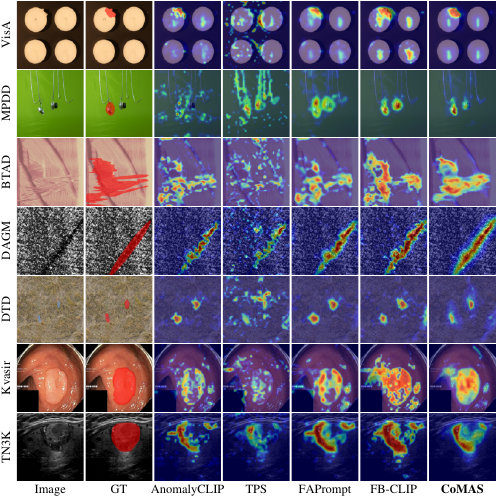}
\vspace{-13pt}%
\captionof{figure}{Anomaly maps on unseen industrial and medical datasets. Ground-truth anomaly regions are highlighted in red.}
\label{fig:qualitative}
\vspace{-16pt}%
\end{table}

\vspace{2pt}
\noindent\textbf{Structural decoder.}
The structural decoder adjusts the frozen DINO features with a residual mapping of small initial scale and then applies
background centering before reading the anchors,
\begin{gather}
\bm z_i^k=\operatorname{norm}\big(\bm d_i^k+\kappa\,g(\operatorname{LN}(\bm d_i^k))\big),
\label{eq:dino_proj}\\
\hat{\bm z}_i^k=\bm z_i^k-\lambda_{\rm bg}\,\omega_i\bm\mu^k,\qquad
\bm\mu^k=\frac{\sum_j\omega_j\bm z_j^k}{\sum_j\omega_j},
\label{eq:bg_centering}
\end{gather}
where $g$ is a small MLP and the learned scale $\kappa$ starts near zero, so this mapping starts from the frozen features. The background weight $\omega_i\in[0,1]$ is one minus the cosine similarity between patch $i$ and
the DINO class token, min--max normalized over the image. \textit{Background centering} thus
suppresses the component shared by the background and leaves the object less affected. A two-layer projection $f_d$ maps the
centered features into the CLIP text space, and the scores of all layers are averaged,
\begin{equation}
P_{\rm str}(i)
=\frac{1}{|\mathcal K|}\sum_{k\in\mathcal K}
\sigma\big(\langle\operatorname{norm}(f_d(\hat{\bm z}_i^k)),\bm a\rangle/\tau_s\big),
\label{eq:dino_prediction}
\end{equation}
with its own temperature $\tau_s$. Because $f_d$ is a small projection of frozen features, the structural decoder
has limited capacity to fit the source through its own features (Table~\ref{tab:constraints}), and its logits are
bounded by $\|\bm a\|/\tau_s$, so a larger anchor separation can help it fit the source. In the trained model, the gradient of the structural loss
points more towards increasing the anchor separation than that of the semantic loss, with a mean cosine of $0.41$
against $0.10$ at the anchors and $0.63$ against $0.51$ at the prompt (supplementary material).

\vspace{2pt}
\noindent\textbf{Fusion.}
The two maps are averaged,
\begin{equation}
P(i)=\tfrac12\big(P_{\rm sem}(i)+P_{\rm str}(i)\big).
\label{eq:evidence_fusion}
\end{equation}

\subsection{Training and Inference}
\label{sec:training_inference}

\noindent\textbf{Training.}
All encoders stay frozen, and the prompt, DGA, CMRG, and the structural decoder are trained. Each pixel map $Q$ is supervised with a focal~\cite{lin2017focal} and an $\ell_1$ loss against the mask $\bm M$,
$\ell_{\rm seg}(Q)=\ell_{\rm focal}(Q,\bm M)+\ell_1(Q,\bm M)$, and the image score with a focal loss $\ell_{\rm img}$
against the label $y$,
\begin{equation}
\begin{aligned}
\mathcal L={}&\ell_{\rm seg}(P)
+\lambda_{\rm sem}\ell_{\rm seg}(P_{\rm sem})
+\lambda_{\rm str}\ell_{\rm seg}(P_{\rm str})\\
&+\lambda_{\rm base}\ell_{\rm seg}(P_{\rm base})
+\ell_{\rm img}(p_{\rm img},y).
\end{aligned}
\label{eq:total_loss}
\end{equation}
Separate segmentation losses supervise each decoder and back-propagate to the shared anchors. The base
term supervises the score map of the adapted features before the residual, on detached anchors,
\begin{equation}
P_{\rm base}(i)=\sigma\Big(\sum_{k,r}\big\langle\operatorname{norm}(\hat{\bm c}_i^{k,r}),\operatorname{sg}[\bm a]\big\rangle/\tau\Big),
\label{eq:base_map}
\end{equation}
where $\operatorname{sg}$ denotes stop-gradient, and logits are summed over layers and scales. This term supervises adapted features before CMRG and zero-point calibration without updating the anchors, preserving their discriminative ability.

\vspace{2pt}
\noindent\textbf{Image score.}
The image score combines a global score of the adapted class token,
\begin{equation}
p_{\rm cls}=\sigma\Big(\sum_{k,r}\big\langle\operatorname{norm}(\hat{\bm c}_{\rm cls}^{k,r}),\bm a\big\rangle/\tau\Big),
\label{eq:cls_score}
\end{equation}
which, unlike Eq.~\eqref{eq:base_map}, passes gradient to the anchors, and a local score $p_{\rm pool}$, the mean of
the top $3\%$ of $P$. The two are combined on the logit scale,
\begin{equation}
p_{\rm img}=\sigma\big(\operatorname{logit}(p_{\rm cls})+\lambda_{\rm pool}\operatorname{sg}[\operatorname{logit}(p_{\rm pool})]\big),
\label{eq:image_score}
\end{equation}
where, during training, the stop-gradient blocks the image loss from reaching the pixel maps through pooling.

\vspace{2pt}
\noindent\textbf{Structure-Guided Region Completion (SRC).}
At test time, SRC completes weak responses of the fused map along DINO structure. A support is propagated from the
highest-scoring patches to neighbors with high DINO affinity, and each patch receives a non-negative increment
$\Delta_i\le0.03$ towards this support, weighted by the agreement of the two decoders (supplementary material). The
localization map is
\begin{equation}
P_{\rm loc}=\mathcal G\big(\operatorname{Upsample}(P+\Delta)\big),
\label{eq:structural_completion_main}
\end{equation}
where $\mathcal G$ is Gaussian smoothing. SRC leaves the image score unchanged.

\endgroup
\section{Experiments}
\label{sec:experiments}

\noindent\textbf{Datasets and setting.}
We evaluate \method{} on 15 anomaly detection datasets. The six industrial datasets are MVTec~\citep{MVTec},
VisA~\citep{VisA}, MPDD~\citep{jezek2021deep}, BTAD~\citep{BTAD}, DAGM~\citep{wieler2007weakly}, and DTD-Synthetic
(DTD)~\citep{DTD}. The nine medical datasets are HeadCT~\citep{HeadCT}, BrainMRI~\citep{BrainMRI},
Br35H~\citep{Br35H}, ISIC~\citep{ISIC}, CVC-ClinicDB~\citep{ClinicDB}, CVC-ColonDB~\citep{bernal2012towards},
Kvasir~\citep{kvasir}, Endo~\citep{Endo}, and TN3K~\citep{gong2021multi}. We report image-level AUROC (I-AUROC) and
average precision (I-AP) for detection on nine datasets, and pixel-level AUROC (P-AUROC) and per-region overlap (PRO)~\cite{bergmann2020uninformed}
for localization on twelve. HeadCT, BrainMRI, and Br35H provide only image-level labels. Following the cross-dataset
zero-shot setting, data preparation, and splits of prior work~\cite{zhou2024anomalyclip,fang2025af,hu2026fb,liu2026clip}, we train on the labeled MVTec test split
and evaluate on the other 14 datasets. For MVTec, we train on the labeled VisA test split instead.

\vspace{2pt}
\noindent\textbf{Implementation details.}
As in prior work~\cite{zhou2024anomalyclip,fang2025af}, we use the publicly available CLIP
ViT-L/14@336px~\citep{radford2021learning} with $518\times518$ inputs and take patch features from layers
$\mathcal K=\{6,12,18,24\}$. As the second encoder, we use DINOv3 ViT-L/16~\citep{simeoni2025dinov3} with
$592\times592$ inputs, which gives the same $37\times37$ patch grid. Both encoders stay frozen. The DGA context
averages the four deepest DINO layers, $\mathcal K_{\rm ctx}=\{21,22,23,24\}$. As in
AnomalyCLIP~\cite{zhou2024anomalyclip}, the prompt has 12 learnable context tokens, which we prepend to the phrases
``without defect'' and ``with defect''. The prompt, DGA, CMRG, and the structural decoder are trained with
AdamW~\cite{loshchilov2019decoupled} (learning rate $7\times10^{-5}$, batch size 8). We retain the initial temperature $\tau=0.07$ for all CLIP-based scores and set $\tau_s=0.1$ for the structural decoder. We set $\lambda_{\rm sem}=0.3$, $\lambda_{\rm str}=0.5$,
$\lambda_{\rm base}=0.09$, $\lambda_{\rm bg}=0.5$, $\lambda_{\rm pool}=0.4$, and $\beta=0.15$. All hyperparameters are
set once and shared by all 15 target datasets, without per-dataset tuning. We train for two epochs. Experiments run in PyTorch on two NVIDIA RTX A5000 GPUs, and further details are in the supplementary material.

\begin{table}[t]
{\captionsetup{type=table,position=top}\renewenvironment{table}[1][]{}{}\begin{table}[t]
\centering
\caption{Comparison with DINO-based methods, with two CLIP-only references (\%). Averages over VisA, BTAD, DAGM, DTD (industrial) and HeadCT, BrainMRI, Br35H / ISIC, ClinicDB, ColonDB, TN3K (medical, image / pixel level). SSVP: no medical results, mostly trained on VisA. AVA-DINO: reproduced with its official code. Time, Mem.: latency and peak GPU memory per image (RTX A5000). Param.: trainable (M).}
\label{tab:dino_methods}
\vspace{-6pt}%
\begingroup
\scriptsize
\setlength{\tabcolsep}{3pt}
\resizebox{\columnwidth}{!}{%
\begin{tabular}{@{}l cc cc ccc@{}}
\toprule
 & \multicolumn{2}{c}{Industrial} & \multicolumn{2}{c}{Medical} & Time & Mem. & Param. \\
Method & I-AUC/I-AP & P-AUC/PRO & I-AUC/I-AP & P-AUC/PRO & (ms) & (GB) & (M) \\
\midrule
Bayes-PFL~\citep{qu2025bayesian} & 92.0/90.4 & 95.3/88.5 & 91.1/90.7 & 83.8/67.7 & 313 & \best{2.2} & 27.4 \\
FB-CLIP~\citep{hu2026fb} & \second{94.9}/\second{95.7} & 96.9/89.5 & 95.2/96.0 & 86.1/70.6 & \best{281} & 2.7 & 13.6 \\
\midrule
SSVP~\citep{fu2026ssvp} & 93.6/94.8 & \second{97.5}/\second{92.0} & \nd & \nd & \nd & \nd & \nd \\
Crane+~\citep{salehi2025crane} & 93.7/94.5 & 96.8/91.8 & \second{95.8}/\second{96.7} & \second{86.3}/\second{72.0} & 318 & \second{2.6} & \best{0.14} \\
AVA-DINO~\citep{aqeel2026anomaly} & 88.4/90.0 & 94.6/58.3 & 60.4/65.2 & 82.1/28.9 & 628 & 3.9 & 28.3 \\
\midrule
\method{} (Ours) & \best{95.8}/\best{96.0} & \best{98.3}/\best{93.5} & \best{96.6}/\best{97.4} & \best{88.2}/\best{78.4} & \second{288} & 3.4 & \second{9.4} \\
\bottomrule
\end{tabular}}
\endgroup
\vspace{-6pt}%
\end{table}
\par}
\vspace{16pt}%
{\centering
\includegraphics[width=\linewidth]{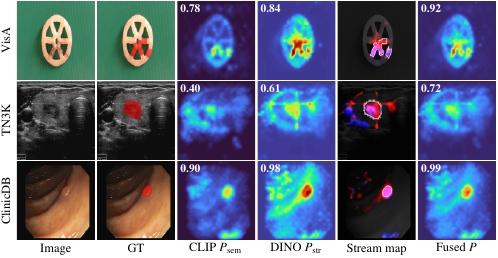}
\vspace{-13pt}%
\captionof{figure}{Maps of the two decoders (ground truth in red, numbers are pixel AP). Stream map: semantic (blue), structural
(red), or both (magenta).}
\label{fig:streams}\par}
\vspace{-18pt}%
\end{table}

\begin{table}[t]
{\captionsetup{type=table,position=top}\renewenvironment{table}[1][]{}{}\begin{table}[t]
\centering
\caption{Component ablation. Str./Sem.\ Dec.: structural / semantic decoder. Without DGA, the semantic decoder reads frozen CLIP features. --: not applicable. I: image AUROC. P: PRO (\%).}
\label{tab:ablation_component}
\vspace{-6pt}%
\begingroup
\fontsize{7}{8}\selectfont
\setlength{\tabcolsep}{3pt}
\resizebox{\columnwidth}{!}{%
\begin{tabular}{@{}cccccccc@{}}
\toprule
DGA & CMRG & Str. Dec. & Sem. Dec. & SRC & VisA (I) & VisA (P) & TN3K (P) \\
\midrule
$\times$ & \checkmark & \checkmark & \checkmark & \checkmark & 80.9 & 90.1 & 70.5 \\
\checkmark & $\times$ & \checkmark & \checkmark & \checkmark & 88.8 & 91.8 & 68.7 \\
\checkmark & \checkmark & $\times$ & \checkmark & \checkmark & 88.1 & \textbf{92.8} & 67.2 \\
-- & -- & \checkmark & $\times$ & \checkmark & 77.8 & 88.1 & 57.3 \\
\checkmark & \checkmark & \checkmark & \checkmark & $\times$ & \textbf{90.5} & 92.0 & 70.5 \\
\midrule
\checkmark & \checkmark & \checkmark & \checkmark & \checkmark & \textbf{90.5} & 92.3 & \textbf{71.3} \\
\bottomrule
\end{tabular}}
\endgroup
\vspace{-8pt}%
\end{table}
\par}
\vspace{18pt}%
{\captionsetup{type=table,position=top}\renewenvironment{table}[1][]{}{}\begin{table}[t]
\centering
\caption{What makes anchor sharing work. Each row changes one factor of \method{} (row 1). Rows 4--6 vary how the structural decoder uses the anchors, rows 7--8 replace the text-derived anchors, and rows 9--12 impose the separation. Structural map: patch AUROC of $P_{\rm str}$ alone on the source (MVTec) and two targets, showing whether a variant weakens the structural decoder itself. $\|\bm a\|$: anchor separation (row 4: anchors of the semantic decoder). I: image AUROC. P: PRO (\%).}
\label{tab:constraints}
\vspace{-6pt}%
\begingroup
\fontsize{7}{8}\selectfont
\setlength{\tabcolsep}{2.5pt}
\newcommand{\grp}[1]{\multicolumn{9}{@{}l}{\textit{#1}}\\}
\resizebox{\columnwidth}{!}{%
\begin{tabular}{@{}rlccccccc@{}}
\toprule
 & & & \multicolumn{3}{c}{Structural map} & \multicolumn{3}{c}{Full model} \\
\cmidrule(lr){4-6}\cmidrule(l){7-9}
\# & Variant & $\|\bm a\|$ & MVTec & VisA & TN3K & VisA (I) & VisA (P) & TN3K (P) \\
\midrule
1 & \method{} & 0.77 & 96.2 & 95.6 & 81.5 & \textbf{90.5} & 92.3 & \textbf{71.3} \\
2 & Strong str.\ decoder & 0.71 & 97.2 & 95.4 & 78.6 & 86.2 & 91.2 & 65.7 \\
3 & w/o str.\ decoder & 0.34 & -- & -- & -- & 88.1 & \textbf{92.8} & 67.2 \\
\midrule
\grp{How the structural decoder uses the anchors}
4 & Own prompt & 0.42 & 97.4 & 95.3 & 82.0 & 89.3 & 91.3 & 65.7 \\
5 & Shared, detached & 0.44 & 95.5 & 94.8 & 82.1 & 89.2 & 92.2 & 70.4 \\
6 & Shared, frozen & 0.27 & 96.5 & 95.2 & 82.0 & 89.7 & 92.0 & 70.0 \\
\midrule
\grp{Anchors without the text encoder}
7 & Fixed random & 0.77 & 97.3 & 95.4 & 82.6 & 89.2 & 92.2 & 66.8 \\
8 & Learned directly & 0.47 & 96.3 & 95.4 & 81.5 & 89.5 & 91.9 & 68.6 \\
\midrule
\grp{Separation imposed}
9 & Fixed at $0.27$ & 0.27 & 95.9 & 95.4 & 82.1 & 89.2 & 91.8 & 68.5 \\
10 & Fixed at $0.77$ & 0.77 & 97.0 & 95.4 & 80.0 & 88.5 & 92.3 & 66.7 \\
11 & Scheduled, text dir.\ & 0.77 & 96.3 & 95.4 & 81.6 & 88.6 & 91.9 & 68.7 \\
12 & Scheduled, random dir.\ & 0.77 & 97.0 & 95.2 & 82.7 & 88.8 & 92.5 & 69.6 \\
\bottomrule
\end{tabular}}
\endgroup
\vspace{-10pt}%
\end{table}
\par}
\end{table}

\subsection{Comparison with State-of-the-Art Methods}
\label{sec:sota}

Table~\ref{tab:main_results} compares \method{} with representative CLIP-based ZSAD methods:
AnomalyCLIP~\citep{zhou2024anomalyclip}, AdaCLIP~\citep{cao2024adaclip}, TPS~\citep{ma2025aligning},
Bayes-PFL~\citep{qu2025bayesian}, FAPrompt~\citep{zhu2025fine}, AF-CLIP~\citep{fang2025af}, DA-CLIP~\citep{liu2026clip},
and FB-CLIP~\citep{hu2026fb}. \method{} achieves the highest I-AUROC on all 9 detection benchmarks and the highest
I-AP on all but BTAD, with the largest margins on MPDD ($+3.7$ I-AUROC) and BrainMRI ($+2.0$). It obtains the highest
PRO on 11 of 12 localization datasets. The gains are largest on the medical data ($6.2$ to $7.4$ points on TN3K, Endo,
and Kvasir) and also clear on industrial textures and surfaces ($2.1$ to $4.0$ points on DTD, DAGM, and BTAD). In
P-AUROC, it leads on 9 of 12 datasets. The strongest competitor changes from dataset to dataset among AF-CLIP, FB-CLIP,
DA-CLIP, and FAPrompt, whereas \method{} ranks first on almost every metric. It trails only in PRO on MPDD (by $2.8$)
and in P-AUROC on MVTec, MPDD, and ISIC (by at most $1.4$). Fig.~\ref{fig:qualitative} shows that \method{} produces more concentrated responses within annotated anomaly regions, with fewer spurious activations in the surrounding background.

Since \method{} also uses a frozen DINOv3 encoder, Table~\ref{tab:dino_methods} compares it with recent DINO-based
methods (per-benchmark results in the supplementary material). \method{} achieves the highest
group averages for all four metrics, including the industrial results reported by SSVP~\citep{fu2026ssvp}, which uses
the same two encoders at the same resolution. Against Crane+~\citep{salehi2025crane}, it gains $2.1$ I-AUROC on the industrial and $6.4$ PRO
on the medical benchmarks. With these encoders held fixed, the anchor-sharing variants of
Table~\ref{tab:constraints} show that the gain depends on how the second encoder is attached. With $9.4$M trainable parameters, \method{} takes $288$\,ms and $3.4$\,GB per image on one RTX A5000, with latency
comparable to FB-CLIP, Bayes-PFL, and Crane+ and half that of AVA-DINO; the second encoder mainly adds memory.

\subsection{Ablation Studies and Analysis}
\label{sec:exp_analysis}

\smallskip
\noindent\textbf{Effect of each component.}
Removing any component lowers PRO on TN3K, and removing any trained component also lowers detection on VisA
(Table~\ref{tab:ablation_component}). Removing DGA, and with it the visual adaptation, costs most in detection ($-9.6$ image AUROC on VisA). CMRG and
the structural decoder matter most for medical localization ($-2.6$ and $-4.1$ PRO on TN3K), and SRC refines
localization without changing the image score. Adding
the shared structural decoder to the single-decoder model, which still draws on DINO through DGA and CMRG, raises the anchor
separation from $0.34$ to $0.77$ and improves detection on VisA by $2.4$ and PRO on TN3K by $4.1$, while PRO on VisA
drops by $0.5$. Conversely, the structural decoder alone is far weaker ($57.3$ PRO on TN3K), so it complements the semantic
decoder rather than replacing it. On TN3K, the full model outperforms both single-decoder variants. In the examples of
Fig.~\ref{fig:streams}, both decoders respond to the anomaly, while false responses occur in different regions:
background for the semantic decoder and edges and texture for the structural decoder.

\begin{figure}[t]
\centering
\includegraphics[width=\linewidth]{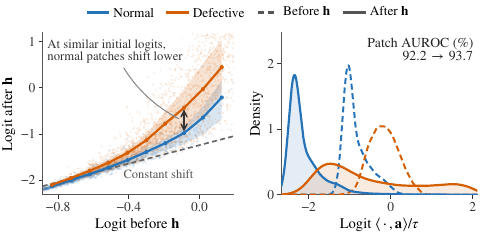}
\vspace{-14pt}%
\caption{\textbf{What CMRG learns} (VisA). Left: patch logit after the residual $\bm h$ against the logit before it;
lines show the mean of normal and defective patches per bin, bands their interquartile range, and the gray dashed line
a constant shift, which preserves ranking.
Right: class-conditional logit densities before (dashed) and after (solid) $\bm h$. Patch AUROC uses all patches.}
\label{fig:cmrg}
\vspace{-6pt}%
\end{figure}

\smallskip
\vspace{2pt}
\noindent\textbf{What makes anchor sharing work.}
Table~\ref{tab:constraints} isolates the factors underlying the gains of \method{}.
\emph{Strong structural decoder} (row 2). Adding an attention adapter (8.4M parameters) before $f_d$ improves source patch
AUROC but reduces TN3K PRO and VisA image AUROC, supporting our lightweight decoder design.
\emph{How the structural decoder uses the anchors} (rows 4--6). With its own prompt, the structural decoder achieves comparable patch AUROC, yet
separate prompts reduce TN3K PRO from $71.3$ to $65.7$. This advantage persists under source-based and per-image
calibration (supplementary material), so it cannot be explained by standalone structural-map accuracy or score
calibration. Reading the shared anchors recovers most of the TN3K gain over row 3, even when the structural loss is
detached from the anchors (row 5) or the anchors are frozen (row 6). Joint training (row 1) adds the rest and a
further VisA detection gain, while increasing the anchor separation from $0.44$ to $0.77$. This detection gain is
consistent with the class-token score reading the anchors directly, without the per-image zero point used for
localization. The full model also outperforms these controls on MPDD (supplementary material).
\emph{Anchors without the text encoder} (rows 7--8). Replacing the text-derived anchors with fixed random vectors matched to the separation of
\method{}, or with vectors learned directly in the joint space, preserves structural-map AUROC but reduces VisA
detection and TN3K PRO, highlighting the importance of the text-derived parameterization.
\emph{Separation imposed} (rows 9--12). Fixing $\|\bm a\|$ at its initial or final value, or matching its training
trajectory with the text or a random direction, fails to reproduce the gains of \method{}. Similarly, the
semantic-consistency margin loss of FB-CLIP~\cite{hu2026fb} triples the anchor separation but lowers PRO on three of
four targets (supplementary material). Increasing the anchor separation alone thus does not explain the benefits of
shared-anchor co-reading.

\smallskip
\vspace{2pt}
\noindent\textbf{What CMRG learns.}
Fig.~\ref{fig:cmrg} (left) compares, for VisA patches, the logit of the full model before and after the
residual. The
residual lowers low-scoring patches more than high-scoring ones, and among patches with similar initial
logits it lowers normal patches more on average than defective ones. It therefore separates the two classes (right) and raises the patch AUROC from
$92.2$ to $93.7$ on VisA and from $75.9$ to $79.4$ on TN3K. Without CMRG, the adapted features themselves assign much
more negative logits to normal patches (mean $-1.75$ against $-0.86$ on VisA), a stronger normal bias, and the model loses $1.7$ image
AUROC on VisA and $2.6$ PRO on TN3K (Table~\ref{tab:ablation_component}). Compared with a DINO-only cue, the full
cross-model cue preserves stronger discrimination in the adapted features while providing a patch-dependent correction
(supplementary material).

\begin{table}[t]
\centering
\caption{Second encoder. \method{} with DINOv3 replaced by other encoders, using the settings of DINOv3 without retuning. I: image AUROC. P: PRO (\%).}
\label{tab:second_encoder}
\vspace{-6pt}%
\begingroup
\fontsize{7}{8}\selectfont
\setlength{\tabcolsep}{3pt}
\resizebox{\columnwidth}{!}{%
\begin{tabular}{@{}lccccc@{}}
\toprule
Second encoder & VisA (I) & VisA (P) & BTAD (P) & TN3K (P) & ClinicDB (P) \\
\midrule
FB-CLIP~\citep{hu2026fb} (CLIP only) & 89.5 & 91.4 & 80.0 & 46.8 & 73.5 \\
\midrule
DINOv2-L/14~\citep{oquab2023dinov2} & 89.8 & 91.1 & 84.3 & 60.4 & 72.5 \\
DINOv2-B/14~\citep{oquab2023dinov2} & 90.0 & \textbf{92.6} & 81.8 & 70.4 & 75.5 \\
C-RADIOv3-L/16~\citep{heinrich2025radiov25} & 88.7 & 88.8 & 78.5 & 69.3 & 75.5 \\
\midrule
DINOv3-L/16~\citep{simeoni2025dinov3} (\method{}) & \textbf{90.5} & 92.3 & \textbf{86.6} & \textbf{71.3} & \textbf{76.5} \\
\bottomrule
\end{tabular}}
\endgroup
\vspace{-10pt}%
\end{table}

\smallskip
\vspace{2pt}
\noindent\textbf{Second encoder.}
Table~\ref{tab:second_encoder} replaces DINOv3, without retuning, by DINOv2~\citep{oquab2023dinov2} in two sizes and
by C-RADIOv3~\citep{ranzinger2024radio,heinrich2025radiov25}, which is distilled from teachers including CLIP.
DINOv2-L/14 transfers worse to the medical targets, while DINOv2-B/14, about a third of the size of DINOv3, stays close
on VisA and the medical targets and exceeds FB-CLIP on every metric. With C-RADIOv3, \method{} falls below FB-CLIP only
on the industrial targets. With every tested encoder, \method{} still raises TN3K PRO far above FB-CLIP ($60.4$ to
$71.3$ against $46.8$), so anchor sharing does not depend on a particular second encoder.

\FloatBarrier

\section{Conclusion}
\label{sec:conclusion}

We identified anchor erosion in CLIP-based ZSAD: visual adaptation weakens the training signal reaching text anchors and limits the growth of their separation. To address this, \method{} enables a lightweight structural decoder on frozen DINO features and a semantic decoder on adapted CLIP features to read and jointly train shared text anchors. A bounded, patch-specific residual further corrects the normal bias of adapted CLIP features. Across 15 industrial and medical datasets, \method{} achieves state-of-the-art detection and localization performance, with particularly large PRO gains on medical benchmarks. Controlled comparisons demonstrate that sharing a common text-derived reference improves cross-domain transfer beyond using separate prompts or simply increasing anchor separation, while joint supervision provides additional gains.

\clearpage
{
    \small
    \bibliographystyle{ieeenat_fullname}
    \bibliography{main}
}
\clearpage
\appendix
\setcounter{figure}{0}
\setcounter{table}{0}
\setcounter{equation}{0}
\renewcommand{\theHfigure}{supp.\arabic{figure}}
\renewcommand{\theHtable}{supp.\arabic{table}}
\renewcommand{\theHequation}{supp.\arabic{equation}}
\maketitlesupplementary
\renewcommand{\thesection}{\Alph{section}}
\renewcommand{\thetable}{S\arabic{table}}
\renewcommand{\thefigure}{S\arabic{figure}}
\renewcommand{\theequation}{S\arabic{equation}}

This supplementary material provides implementation details (Sec.~\ref{sec:supp_implementation}), measurements
of anchor erosion (Sec.~\ref{sec:supp_erosion}), what makes anchor sharing work (Sec.~\ref{sec:supp_sharing}),
analyses of DGA and CMRG (Sec.~\ref{sec:supp_modules_analysis}), and further results (Sec.~\ref{sec:supp_results}).

\section{Implementation Details}
\label{sec:supp_implementation}

\subsection{Prompt and Features}
\label{sec:supp_prompt}

The normal and abnormal prompts share $M=12$ learnable context tokens and differ only in the state phrase:
\begin{align}
P^{n}&=[\bm v_1][\bm v_2]\cdots[\bm v_M][\text{without defect.}],\label{eq:supp_prompt_n}\\
P^{a}&=[\bm v_1][\bm v_2]\cdots[\bm v_M][\text{with defect.}],\label{eq:supp_prompt_a}
\end{align}
where each $\bm v_m$ is initialized from $\mathcal N(0,\,0.01^2\bm I)$. The frozen CLIP text encoder $E_{\rm text}$
maps these prompts to the normalized anchors
\begin{align}
\bm t^{n}&=\operatorname{norm}\big(E_{\rm text}(P^{n})\big),\label{eq:supp_anchor_n}\\
\bm t^{a}&=\operatorname{norm}\big(E_{\rm text}(P^{a})\big).\label{eq:supp_anchor_a}
\end{align}
The Gaussian aggregation of the CLIP patch features follows AF-CLIP~\citep{fang2025af}, with normalized kernels of
standard deviation 4 and window sizes $\mathcal R=\{1,3,5\}$, which gives twelve sequences over the four layers. In
the CMRG cue, $\bar{\bm c}_i$ is the mean of the twelve unit-normalized adapted patch features, before the final
normalization that gives $\tilde{\bm c}_i$.

\subsection{Trainable Parameters and Second Encoders}
\label{sec:supp_modules}

The model has 9.4M trainable parameters: DGA (4.7M), CMRG (3.5M), the structural decoder (1.2M), and the prompt context (0.01M).
For Table~5 of the main paper, DINOv2 (/14) takes $518\times518$ inputs and C-RADIOv3-L (/16) $592\times592$, giving
the same $37\times37$ grid. These encoders have 12, 24, or 32 layers, whereas DINOv3 has 24; we therefore take
features from the layers at the same relative depth as the DINOv3 layers used by \method{}, and set the input dimension
of each module to the feature width of the encoder.

\subsection{Training and Inference}
\label{sec:supp_training}

\vspace{2pt}\noindent\textbf{Losses.} For a map $Q$ and its mask $\bm M$ on the $37\times37$ patch grid ($N$ patches), the
segmentation losses are
\begin{align}
\ell_{\rm focal}(Q,\bm M)&=-\frac1N\sum_{i}(1-u_i)^{\gamma}\log u_i,\label{eq:supp_focal}\\
\ell_1(Q,\bm M)&=\frac1N\sum_{i}\big|Q(i)-\bm M(i)\big|,\label{eq:supp_l1}
\end{align}
where $u_i=Q(i)$ if $\bm M(i)=1$ and $1-Q(i)$ otherwise, $\gamma=4$ as in AF-CLIP~\citep{fang2025af}, and masks are resized
to the patch grid and binarized at $0.5$. The image loss $\ell_{\rm img}(p_{\rm img},y)$ is the same focal term on the
single score $p_{\rm img}$ and label $y$, with no class weighting. During the first 216 training steps, the weight of $P_{\rm str}$ in the fusion
rises linearly from $0$ to $\tfrac12$; after the warm-up and at inference, the two maps are averaged with equal
weights, as in the main paper.

\vspace{2pt}\noindent\textbf{Structure-guided region completion (SRC).} SRC initializes support from high-scoring
patches of the fused map $P$, propagates it to neighbors with similar DINO features, and increases patch scores toward the propagated
support. A soft threshold emphasizes scores above the image-wise 85th percentile $q_{85}$, while an agreement weight
reduces support where the two decoders disagree:
\begin{align}
S_i^{(0)}&=\underbrace{P(i)}_{\text{score}}\;\underbrace{\sigma\big((P(i)-q_{85})/\epsilon\big)}_{\text{soft threshold}}\;\underbrace{\rho_i}_{\text{agreement}}.\label{eq:supp_support}
\end{align}
Here $\epsilon$ controls the softness of the threshold, and $\rho_i=1-\tfrac12|P_{\rm sem}(i)-P_{\rm str}(i)|\in[0.5,1]$
decreases with decoder disagreement. We propagate support for three hops over the eight-connected neighbors $\mathcal N(i)$. Affinities $A_{ij}$ are computed
from the unit-normalized layer-24 DINO features $\bm z_i$ after the residual mapping, and $\eta$ attenuates support at each hop:
\begin{align}
A_{ij}&=\sigma\Big(\kappa_{\rm src}\big(\langle\bm z_i,\bm z_j\rangle-\theta\big)\Big),\label{eq:supp_aff}\\
S_i^{(t+1)}&=\max\Big(S_i^{(t)},\,\eta\max_{j\in\mathcal N(i)}A_{ij}S_j^{(t)}\Big).\label{eq:supp_prop}
\end{align}
After three hops, we set $S_i=S_i^{(3)}$. We increase $P(i)$ only where support exceeds its current score, weighting
the increment by $\rho_i$ and capping it at $\delta$:
\begin{align}
\Delta_i&=\min\Big\{\delta,\;\rho_i\big[S_i-P(i)\big]_+\Big\}.\label{eq:supp_inc}
\end{align}
We use $\kappa_{\rm src}=20$, $\theta=0.8$, $\epsilon=0.05$, $\eta=0.85$, and $\delta=0.03$. The completed map $P(i)+\Delta_i$ is upsampled bilinearly and smoothed
with a Gaussian ($\sigma=5$ pixels). SRC does not change the image score.

\vspace{2pt}\noindent\textbf{Inference cost.} We measure all methods in Table~2 of the main paper on one RTX A5000 with batch size 1 and FP32,
using 50 preprocessed BTAD images after 10 warm-up passes. Timing covers the input tensor to the final anomaly map
and image score, including upsampling and smoothing. Memory is the peak allocation.

\section{Anchor Erosion}
\label{sec:supp_erosion}

\begin{figure*}[t]
\centering
\includegraphics[width=\textwidth]{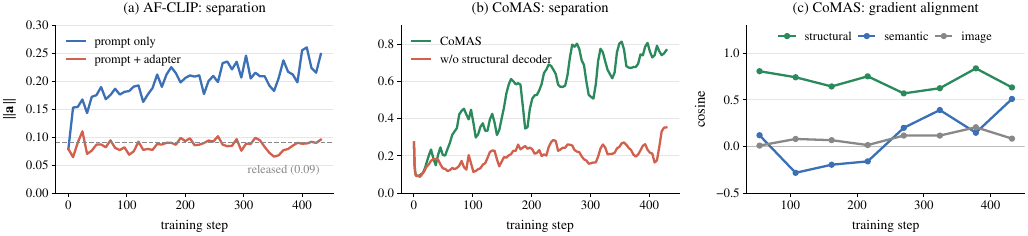}
\vspace{-6pt}
\caption{Training dynamics. (a) Anchor separation of AF-CLIP retrained with its official code, with the adapter
bypassed or trained. (b) Anchor separation of \method{} with and without the structural decoder. (c) \method{}: mean per-batch cosine
between the negative gradient of each loss term and the direction that increases the anchor separation, at the prompt.}
\label{fig:supp_erosion}
\vspace{-6pt}
\end{figure*}

\begin{table}[t]
\centering
\caption{Settings of the anchor controls in Table~4 of the main paper (same rows). Text: encoded from the learnable
prompt; vectors: anchors in the joint space without the text encoder. \emph{Str.\ reads}: anchors scored by the structural decoder
(shared: those of the semantic decoder; own: a second prompt; --: none). \emph{Grad.\ paths}: decoders whose losses update the
anchors. \method{} traj.: the separation of \method{} at each step. Rows 9--11 set $\|\bm a\|$ by a symmetric rotation
of the unit anchors; row 12 rotates the abnormal anchor in a fixed random plane; in rows 7--12, both decoders and the image score use the modified anchors.}
\label{tab:supp_setup}
\footnotesize
\setlength{\tabcolsep}{3pt}
\renewcommand{\arraystretch}{0.9}
\resizebox{\linewidth}{!}{%
\begin{tabular}{@{}cllll@{}}
\toprule
 & Anchors & Str.\ reads & Grad.\ paths & $\|\bm a\|$ \\
\midrule
1 & text & shared & Sem., Str. & learned \\
2 & text & shared, strong dec. & Sem., Str. & learned \\
3 & text & -- & Sem. & learned \\
\midrule
4 & text, two prompts & own & Sem.; Str. & learned \\
5 & text & shared & Sem. & learned \\
6 & text & shared & none & $0.27$ \\
\midrule
7 & random vectors & shared & none & $0.77$ \\
8 & vectors, text init. & shared & Sem., Str. & learned \\
\midrule
9 & text, rescaled & shared & Sem., Str. & $0.27$ \\
10 & text, rescaled & shared & Sem., Str. & $0.77$ \\
11 & text direction, rescaled & shared & none & \method{} traj. \\
12 & random direction, rescaled & shared & none & \method{} traj. \\
\bottomrule
\end{tabular}}
\end{table}

\begin{table}[t]
\centering
\caption{How the structural decoder uses the anchors: rows 1 and 4--6 of Table~4 of the main paper, with BTAD and MPDD added.
I: image AUROC. P: PRO (\%). Bold: best per column.}
\label{tab:supp_howuses}
\footnotesize
\setlength{\tabcolsep}{4pt}
\resizebox{\linewidth}{!}{%
\begin{tabular}{@{}rlcccccc@{}}
\toprule
\# & Variant & $\|\bm a\|$ & VisA (I) & VisA (P) & BTAD (P) & MPDD (P) & TN3K (P) \\
\midrule
1 & \method{} & 0.77 & \textbf{90.5} & \textbf{92.3} & 86.6 & \textbf{89.9} & \textbf{71.3} \\
4 & Own prompt & 0.42 & 89.3 & 91.3 & 85.9 & 89.3 & 65.7 \\
5 & Shared, detached & 0.44 & 89.2 & 92.2 & \textbf{86.8} & 87.7 & 70.4 \\
6 & Shared, frozen & 0.27 & 89.7 & 92.0 & 84.3 & 88.5 & 70.0 \\
\bottomrule
\end{tabular}}
\end{table}

\begin{table}[b]
\centering
\caption{Fusing the two maps after calibration, with shared or separate anchors (own-prompt variant). None: no calibration beyond that of \method{}. Per image:
min--max normalization of each map. Source: each map is standardized with its MVTec statistics, averaged, and mapped
back to the scale of $P_{\rm sem}$. Bold: higher of shared / separate. I: image AUROC. P: PRO (\%).}
\label{tab:supp_calib}
\footnotesize
\setlength{\tabcolsep}{3pt}
\resizebox{\linewidth}{!}{%
\begin{tabular}{@{}llccccc@{}}
\toprule
Calibration & Anchors & VisA (I) & VisA (P) & BTAD (P) & MPDD (P) & TN3K (P) \\
\midrule
None & shared & \textbf{90.5} & \textbf{92.3} & \textbf{86.6} & \textbf{89.9} & \textbf{71.3} \\
 & separate & 89.3 & 91.3 & 85.9 & 89.3 & 65.7 \\
\midrule
Source & shared & \textbf{90.4} & \textbf{92.4} & \textbf{86.7} & \textbf{90.0} & \textbf{71.3} \\
 & separate & 89.3 & 91.4 & 85.8 & 89.3 & 66.3 \\
\midrule
Per image & shared & \textbf{81.2} & \textbf{90.6} & \textbf{79.3} & \textbf{88.4} & \textbf{72.0} \\
 & separate & 77.9 & 89.9 & 78.4 & 87.6 & 67.5 \\
\bottomrule
\end{tabular}}
\end{table}

\begin{table*}[t]
\centering
\caption{Effect of the semantic-consistency (SC) loss on FB-CLIP and \method{}. FB-CLIP is retrained with its official
code on MVTec for one epoch. Bold: higher of each pair. I: image AUROC. P: PRO (\%).}
\label{tab:fbclip_sc}
\footnotesize
\setlength{\tabcolsep}{4pt}
\begin{tabular*}{\textwidth}{@{\extracolsep{\fill}}lccccccc@{}}
\toprule
 & $\|\bm a\|$ & VisA (I) & VisA (P) & BTAD (P) & MPDD (P) & ClinicDB (P) & TN3K (P) \\
\midrule
FB-CLIP w/o semantic-consistency loss & 0.20 & 88.2 & \textbf{90.0} & \textbf{76.4} & 90.2 & \textbf{71.1} & \textbf{49.8} \\
FB-CLIP w/ semantic-consistency loss & 0.59 & \textbf{88.8} & 89.0 & 73.9 & \textbf{90.3} & 70.2 & 45.5 \\
\midrule
\method{} w/o semantic-consistency loss (ours) & 0.77 & \textbf{90.5} & \textbf{92.3} & \textbf{86.6} & \textbf{89.9} & \textbf{76.5} & 71.3 \\
\method{} w/ semantic-consistency loss & 0.79 & 87.6 & 92.1 & 86.2 & 89.6 & 75.1 & \textbf{74.2} \\
\bottomrule
\end{tabular*}
\end{table*}

\subsection{Measuring Anchor Erosion}
\label{sec:supp_measure}

\vspace{2pt}\noindent\textbf{Across methods.} For Fig.~\ref{fig:motivation}(c) of the main paper, we load the released checkpoints of
AnomalyCLIP~\citep{zhou2024anomalyclip}, FAPrompt~\citep{zhu2025fine}, AF-CLIP~\citep{fang2025af}, FiLo~\citep{gu2024filo},
and Bayes-PFL~\citep{qu2025bayesian}, encode their normal and abnormal prompts, and report the separation
$\|\bm a\|=\|\bm t^a-\bm t^n\|$ of the normalized anchors, before and after training (each with its own initialization;
FAPrompt and FiLo anchors are averaged over prompts and images). Since the methods differ in prompt design and schedule, Fig.~\ref{fig:motivation}(c) reports the change in separation during
training rather than the final value alone.

\vspace{2pt}\noindent\textbf{With and without the adapter.} To isolate the effect of visual adaptation, we
retrain AF-CLIP with its official code, losses, and data, with the adapter either trained or bypassed. In the latter
case, the prompt is trained on frozen CLIP features. From the same initialization, the separation grows to $0.25$ with the
prompt alone but only to $0.10$ with the adapter, close to the released checkpoint; Fig.~\ref{fig:supp_erosion}(a)
shows that the gap opens early and persists. This is the controlled comparison marked in Fig.~\ref{fig:motivation}(c).

\vspace{2pt}\noindent\textbf{Gradient at the prompt.} To examine how the adapter changes the training signal at the prompt, we record, in the same
two runs, the norm of the gradient of the pixel loss with respect to the learnable context, after back-propagation
through the frozen text encoder, every 24 steps on a fixed set of four MVTec batches (Fig.~2(a) of the main paper). With
the adapter bypassed, this norm is 2--12 times that with the adapter, and the ratio increases during training.

\vspace{2pt}\noindent\textbf{Centered term.} To see what kind of signal reaches the anchors, we apply the training pixel loss to
the patch logits $m_i=\langle\bm q_i,\bm a\rangle/\tau$ of each feature set (patch features $\bm q_i$, temperature $\tau$), split the anchor gradient into a part
along the mean feature of the image and a centered part (Fig.~2(b) of the main paper), and report the norm of the
centered part normalized by the summed magnitude of the logit derivatives,
$\|\sum_i\ell'_i(\bm q_i-\bar{\bm q})\|/\sum_i|\ell'_i|$, where $\ell'_i$ is the derivative of this loss with respect to $m_i$. The ratio is measured on a stratified subset of the MVTec
images and averaged over the anomalous ones (and over the four feature layers for the structural decoder), with a patch
labeled defective if it contains any defective pixel. On the trained model it is about $4\%$ for frozen and adapted CLIP
features and $36\%$ for the structural decoder, up from $1\%$ at initialization; with the training patch labels
instead, the ordering is the same ($3\%$ against $53\%$).

\subsection{Gradient Alignment}
\label{sec:supp_gradient}

Using the trained model, we compute gradient alignment on 32 MVTec batches. We measure the cosine between the negative
gradient of each loss and the gradient of $\|\bm t^a-\bm t^n\|$, both at the text embeddings before normalization and at
the prompt, and average over batches. The structural loss is more aligned than the
semantic loss ($0.41$ against $0.10$ at the text embeddings, $0.63$ against $0.51$ at the prompt), and the image loss is nearly
orthogonal. Without the structural decoder, the semantic loss reaches only $0.33$ at the prompt. Fig.~\ref{fig:supp_erosion}(c)
shows that, at the prompt, the structural gradient remains more aligned with increasing anchor separation than the
semantic gradient at every plotted checkpoint after initialization, and Fig.~\ref{fig:supp_erosion}(b) shows the corresponding separation.

\section{What Makes Anchor Sharing Work}
\label{sec:supp_sharing}

\subsection{Anchor Controls}
\label{sec:supp_controls}

Sec.~\ref{sec:supp_erosion} characterizes how the anchors are trained. Here we separate the benefit of sharing the
anchors as a scoring reference from that of updating them jointly.
Table~\ref{tab:supp_setup} lists how each control of Table~4 of the main paper differs from \method{}. Every control is
trained from scratch with the recipe of \method{}. In rows 9--12, the separation is imposed at every training step and
at inference, before any decoder reads the anchors: rows 9--11 rotate the anchors encoded from the prompt to the
target separation, and row 12 sets two fixed random unit vectors to it. In rows 9--10, the prompt is trained and the
gradients of both decoders reach it through the rotated anchors, so only the anchor direction is learned. In rows
11--12, the direction is fixed (the initial text direction with the prompt frozen, or a random direction) and nothing
in the anchors is trained. The structural-map AUROC in Table~4 is computed over pooled patches from a stratified subset. A patch is labeled
defective if it contains any defective pixel. Table~\ref{tab:supp_howuses}
gives the controls that change how the structural decoder uses the anchors (rows 4--6): scoring
against the shared anchors, even when they are detached or
frozen, already recovers most of the TN3K gain over the model without the structural decoder (row 3 of Table~4), and joint
training adds the rest. To test whether differences in map scale explain the lower performance of separate anchors, we calibrate both
maps before fusion, either per image or using source statistics (Table~\ref{tab:supp_calib}). The shared-anchor advantage remains under both schemes.

\begin{figure}[t]
\centering
\includegraphics[width=\linewidth]{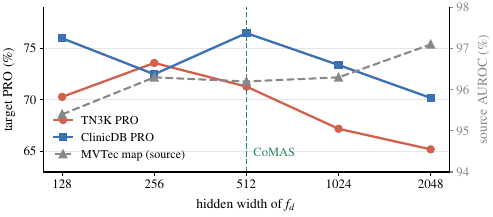}
\vspace{-14pt}
\caption{Width of the structural decoder. PRO on two medical targets (left axis) and patch AUROC of the structural map
on the MVTec source (right axis, dashed).}
\label{fig:supp_capacity}
\vspace{-6pt}
\end{figure}

\begin{figure*}[t]
\centering
\begin{minipage}[t]{0.49\textwidth}\centering
\includegraphics[width=\linewidth]{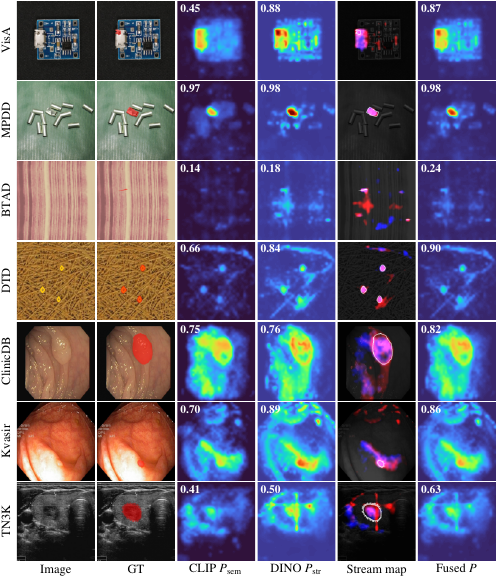}\\[-1pt]{\small (a)}
\end{minipage}\hfill
\begin{minipage}[t]{0.49\textwidth}\centering
\includegraphics[width=\linewidth]{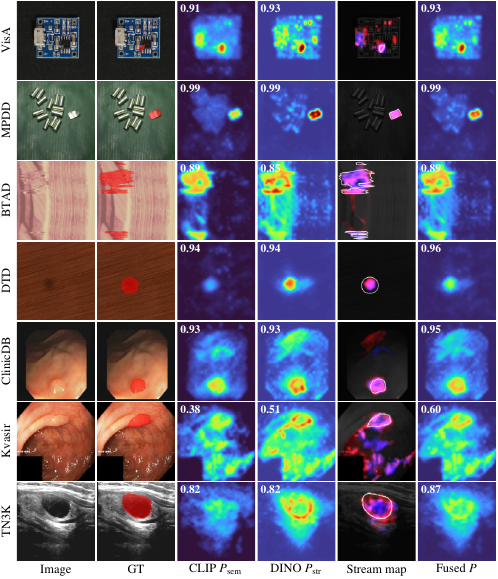}\\[-1pt]{\small (b)}
\end{minipage}
\vspace{-6pt}
\caption{Maps of the two decoders on unseen images, as in Fig.~5 of the main paper (ground truth in red, numbers
are pixel AP). Stream map: semantic (blue), structural (red), or both (magenta), shown where each map exceeds
$0.45$ of its 99.5th percentile. Each panel shows one image per dataset.}
\label{fig:supp_streams}
\vspace{-6pt}
\end{figure*}

\subsection{Semantic-Consistency Loss}
\label{sec:supp_margin}

The controls in rows 10--12 of Table~4 of the main paper match the full model's anchor separation but achieve lower
VisA detection AUROC and TN3K PRO. We therefore also test
a loss that increases the separation during training. FB-CLIP~\citep{hu2026fb} adapts visual features and directly regularizes image--text alignment
with a semantic-consistency (SC) loss. Computed from the similarities between the pooled last-layer image feature and
the normal and abnormal text features, it combines an entropy term that encourages confident predictions with a margin
term that enforces a gap between the two similarities, without patch-level supervision.
We retrain FB-CLIP with its official code, data, and schedule for one epoch, with and without this term,
and add the same term, with the same weights, to \method{} (Table~\ref{tab:fbclip_sc}). In FB-CLIP, SC nearly triples the separation
($0.20$ to $0.59$) but lowers PRO on four of the five targets (VisA, BTAD, ClinicDB, and TN3K), while MPDD
changes little. In \method{}, the separation changes little ($0.77$ to $0.79$); VisA image
AUROC falls by $2.9$ and ClinicDB PRO by $1.4$, TN3K PRO rises by $2.9$, and the other targets change little.
Thus, SC can substantially increase anchor separation, as in FB-CLIP, without consistently improving localization.

\subsection{Width of the Structural Decoder}
\label{sec:supp_capacity}

Fig.~\ref{fig:supp_capacity} varies the hidden width of the projection in the structural decoder. Wider
decoders fit the source better but lower the PRO on both medical targets, by up to about six points. Narrower decoders
give mixed results. The strong decoder in Table~4 of the main paper follows the same trend.

\begin{table}[t]
\centering
\caption{Orthogonality of the CMRG residual $\bm h_i$ to the aggregated CLIP feature $\tilde{\bm c}_i$ (mean absolute
values over patches).}
\label{tab:supp_geom}
\footnotesize
\setlength{\tabcolsep}{5pt}
\begin{tabular}{@{}lcccc@{}}
\toprule
 & VisA & BTAD & MPDD & TN3K \\
\midrule
$|\cos(\tilde{\bm c}_i,\bm h_i)|$ & 0.10 & 0.10 & 0.11 & 0.11 \\
$|\langle\tilde{\bm c}_i,\bm h_i\rangle|$ & 0.016 & 0.016 & 0.017 & 0.017 \\
\bottomrule
\end{tabular}
\end{table}

\begin{table}[t]
\centering
\caption{Effect of the CMRG cue. Patch AUROC (\%) of the CLIP score over all test patches, as in Fig.~6 of the main
paper: before the residual, the score is $\langle\tilde{\bm c}_i,\bm a\rangle$ of the aggregated CLIP feature; after it,
$\langle\bm v_i,\bm a\rangle$ with $\bm v_i=\operatorname{norm}(\tilde{\bm c}_i+\bm h_i)$. Bold: higher of the two cues
at each stage.}
\label{tab:cue}
\footnotesize
\setlength{\tabcolsep}{2pt}
\newcommand{\ba}[2]{#1\,$\to$\,#2}
\begin{tabular*}{\linewidth}{@{\extracolsep{\fill}}lcccc@{}}
\toprule
CMRG cue & VisA & BTAD & MPDD & TN3K \\
\midrule
DINO only & \ba{88.1}{92.5} & \ba{92.1}{93.1} & \ba{86.9}{\textbf{91.0}} & \ba{\textbf{79.4}}{\textbf{81.5}} \\
Cross-model (ours) & \ba{\textbf{92.2}}{\textbf{93.7}} & \ba{\textbf{92.8}}{\textbf{93.5}} & \ba{\textbf{87.0}}{88.1} & \ba{75.9}{79.4} \\
\bottomrule
\end{tabular*}
\end{table}

\begin{table}[t]
\centering
\caption{DGA context layers $\mathcal K_{\rm ctx}$. I: image AUROC. P: PRO (\%).}
\label{tab:ctx_layers}
\begingroup
\fontsize{7}{8}\selectfont
\setlength{\tabcolsep}{3pt}
\resizebox{\columnwidth}{!}{%
\begin{tabular}{@{}lcccc@{}}
\toprule
$\mathcal K_{\rm ctx}$ & VisA (I) & VisA (P) & TN3K (P) & ClinicDB (P) \\
\midrule
$\{21,22,23,24\}$ (\method{}) & \textbf{90.5} & \textbf{92.3} & \textbf{71.3} & 76.5 \\
$\{19,\dots,24\}$ & 89.4 & 91.1 & 69.0 & 73.9 \\
$\{6,12,18,24\}$ & 89.8 & 91.6 & 68.3 & \textbf{79.1} \\
\bottomrule
\end{tabular}}
\endgroup
\end{table}

\section{Analysis of DGA and CMRG}
\label{sec:supp_modules_analysis}

\vspace{2pt}\noindent\textbf{Residual geometry.} The main paper approximates the corrected logit by the feature term
plus the residual term, assuming that the residual $\bm h_i$ is nearly orthogonal to the aggregated CLIP feature
$\tilde{\bm c}_i$. Table~\ref{tab:supp_geom} measures this on 30 images per category. The small mean absolute cosine supports the assumption. The approximation neglects the cross term in
$\|\tilde{\bm c}_i+\bm h_i\|^2=1+2\langle\tilde{\bm c}_i,\bm h_i\rangle+\beta^2$, with $\beta=\|\bm h_i\|=0.15$. The small
residual norm and the mean absolute inner product (below $0.02$) support approximating the normalization factor by one
on average.

\vspace{2pt}\noindent\textbf{Cross-model cue.} Table~\ref{tab:cue} tests whether including adapted CLIP features in the cue improves patch discrimination.
The DINO-only cue omits the projected CLIP term $\psi_c(\bar{\bm c}_i)$ from Eq.~(7) of the main paper. The two
variants are trained separately using the same training protocol. We compare them using the patch AUROC of the CLIP score before and after the residual. The residual raises the AUROC for both cues on every target.
The cross-model cue yields higher AUROC on VisA and BTAD at both stages. On MPDD, the cues are similar before the
residual, but DINO-only is higher afterward; on TN3K, DINO-only is higher at both stages. The benefit to the CLIP score
therefore depends on the target. For the final anomaly map, the cross-model cue yields higher TN3K PRO ($71.3$ against
$67.7$), a measure distinct from CLIP-score discrimination.

\vspace{2pt}\noindent\textbf{Context layers.} Table~\ref{tab:ctx_layers} varies the DINO layers averaged into the
context map $\bm D_{\rm ctx}$. The four deepest layers, used by \method{}, give the best VisA image AUROC, VisA PRO,
and TN3K PRO. With six layers or with layers sampled across the whole depth, VisA image AUROC drops from $90.5$ to
$89.4$ and $89.8$, and TN3K PRO from $71.3$ to $69.0$ and $68.3$. ClinicDB behaves differently: the layers sampled
across the depth raise its PRO from $76.5$ to $79.1$, so the preferred depth of the context varies with the target.

\begin{table}[t]
\centering
\caption{Comparison with DINO-based zero-shot methods on all benchmarks (\%). Image level: AUROC/AP, pixel level:
AUROC/PRO. Bold and underlined: best and second best. --: not reported. SSVP and Crane+ are from their papers,
AVA-DINO is reproduced with its official code.}
\label{tab:supp_dino_full}
\footnotesize
\setlength{\tabcolsep}{3pt}
\renewcommand{\pair}[2]{#1/#2}
\resizebox{\linewidth}{!}{%
\begin{tabular}{@{}lcccc@{}}
\toprule
Dataset & \makecell{SSVP~\citep{fu2026ssvp}\\arXiv'26} & \makecell{Crane+~\citep{salehi2025crane}\\BMVC'26} & \makecell{AVA-DINO~\citep{aqeel2026anomaly}\\ICIP'26} & \makecell{\method{}\\(Ours)} \\
\midrule
\multicolumn{5}{@{}l}{\emph{Industrial, image level AUROC/AP}} \\
MVTec & \pair{93.0}{96.7} & \pair{\best{93.9}}{\best{97.6}} & -- & \pair{\best{93.9}}{\second{97.0}} \\
VisA & \pair{\second{88.2}}{\second{90.4}} & \pair{83.6}{86.7} & \pair{73.3}{77.2} & \pair{\best{90.5}}{\best{91.9}} \\
MPDD & -- & \pair{\second{81.0}}{\second{84.1}} & \pair{70.9}{77.6} & \pair{\best{83.8}}{\best{89.8}} \\
BTAD & \pair{94.2}{93.6} & \pair{\best{96.3}}{\best{97.0}} & \pair{88.8}{\second{95.8}} & \pair{\second{94.7}}{\second{95.8}} \\
DAGM & \pair{98.0}{\best{97.4}} & \pair{\second{98.9}}{96.1} & \pair{93.6}{87.6} & \pair{\best{99.2}}{\second{96.7}} \\
DTD & \pair{94.0}{98.0} & \pair{95.8}{98.2} & \pair{\second{98.1}}{\second{99.3}} & \pair{\best{98.6}}{\best{99.4}} \\
\midrule
\multicolumn{5}{@{}l}{\emph{Industrial, pixel level AUROC/PRO}} \\
MVTec & \pair{\best{92.2}}{\best{89.0}} & \pair{\second{91.2}}{\second{88.1}} & -- & \pair{\second{91.2}}{\second{88.1}} \\
VisA & \pair{\second{96.2}}{90.5} & \pair{95.3}{\second{90.6}} & \pair{95.2}{73.5} & \pair{\best{96.7}}{\best{92.3}} \\
MPDD & -- & \pair{\best{97.6}}{\best{93.2}} & \pair{92.0}{50.8} & \pair{\second{96.2}}{\second{89.9}} \\
BTAD & \pair{96.5}{84.7} & \pair{\second{96.7}}{\best{86.8}} & \pair{92.2}{46.3} & \pair{\best{97.8}}{\second{86.6}} \\
DAGM & \pair{\best{99.4}}{\best{98.4}} & \pair{96.2}{93.8} & \pair{92.2}{45.1} & \pair{\second{99.2}}{\second{97.3}} \\
DTD & \pair{98.1}{94.3} & \pair{98.8}{\second{96.0}} & \pair{\second{99.0}}{68.5} & \pair{\best{99.4}}{\best{97.9}} \\
\midrule
\multicolumn{5}{@{}l}{\emph{Medical, image level AUROC/AP}} \\
HeadCT & -- & \pair{\second{94.6}}{\best{95.4}} & \pair{60.4}{55.9} & \pair{\best{94.8}}{\second{95.3}} \\
BrainMRI & -- & \pair{\second{96.3}}{\second{97.4}} & \pair{60.8}{81.6} & \pair{\best{97.2}}{\best{98.9}} \\
Br35H & -- & \pair{\second{96.4}}{\second{97.2}} & \pair{60.1}{58.1} & \pair{\best{97.8}}{\best{97.9}} \\
\midrule
\multicolumn{5}{@{}l}{\emph{Medical, pixel level AUROC/PRO}} \\
ISIC & -- & \pair{\second{90.6}}{\second{83.2}} & \pair{90.3}{31.8} & \pair{\best{93.4}}{\best{90.2}} \\
ClinicDB & -- & \pair{\second{88.3}}{\second{74.5}} & \pair{79.4}{25.1} & \pair{\best{89.9}}{\best{76.5}} \\
ColonDB & -- & \pair{\best{86.0}}{\best{78.6}} & \pair{74.7}{26.1} & \pair{\second{85.1}}{\second{75.7}} \\
Kvasir & -- & -- & \pair{\second{69.8}}{\second{10.5}} & \pair{\best{87.6}}{\best{64.9}} \\
Endo & -- & -- & \pair{\second{74.4}}{\second{19.8}} & \pair{\best{90.3}}{\best{77.2}} \\
TN3K & -- & \pair{80.4}{\second{51.7}} & \pair{\second{84.1}}{32.9} & \pair{\best{84.5}}{\best{71.3}} \\
\bottomrule
\end{tabular}}
\end{table}

\section{Further Results}
\label{sec:supp_results}

\begin{figure*}[t]
\centering
\includegraphics[width=\textwidth]{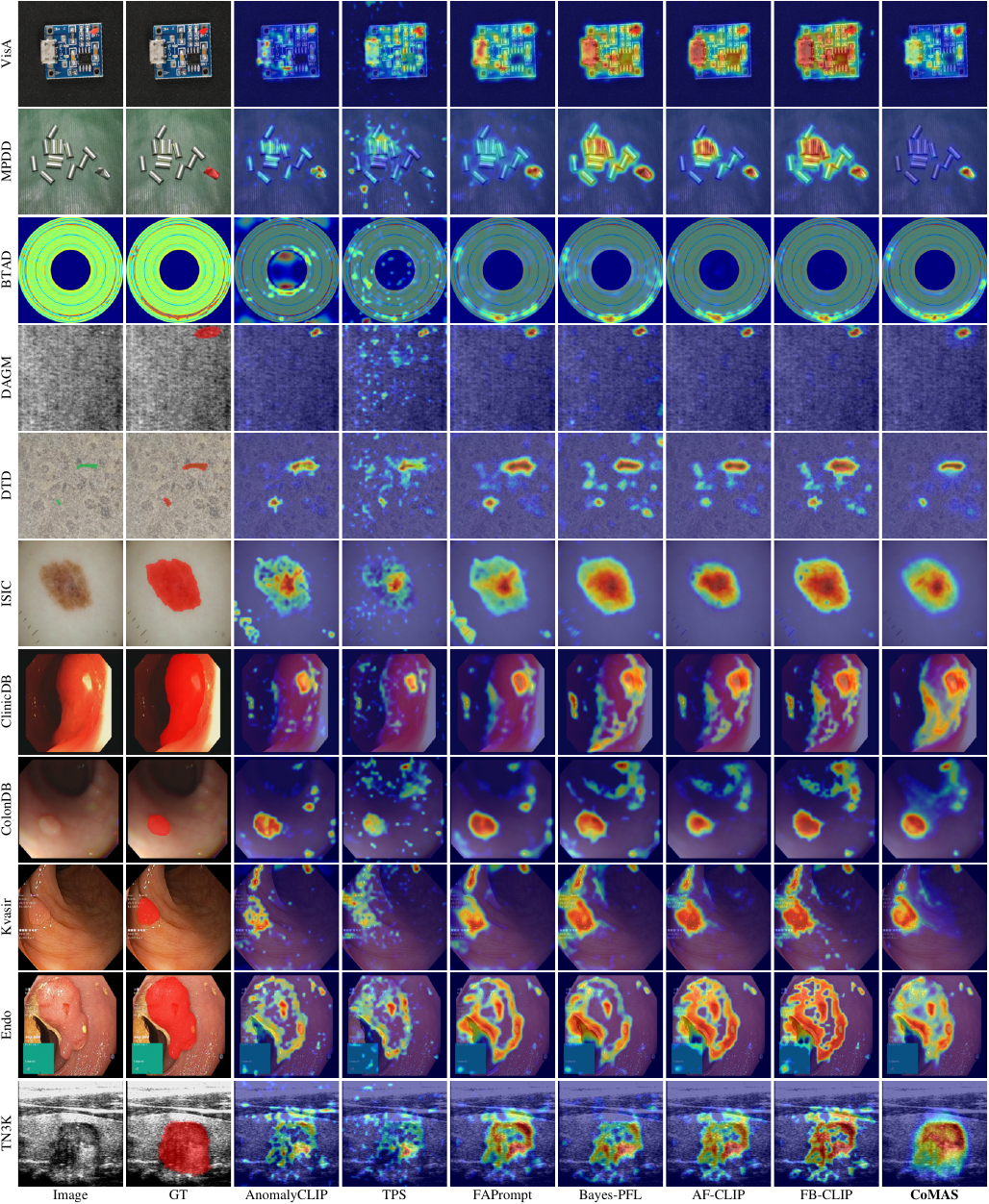}
\vspace{-6pt}
\caption{Anomaly maps on industrial and medical images from unseen datasets (ground truth in red). All baselines use
their official code and released weights.}
\label{fig:supp_compare}
\vspace{-6pt}
\end{figure*}

\begin{figure*}[t]
\centering
\includegraphics[width=\textwidth]{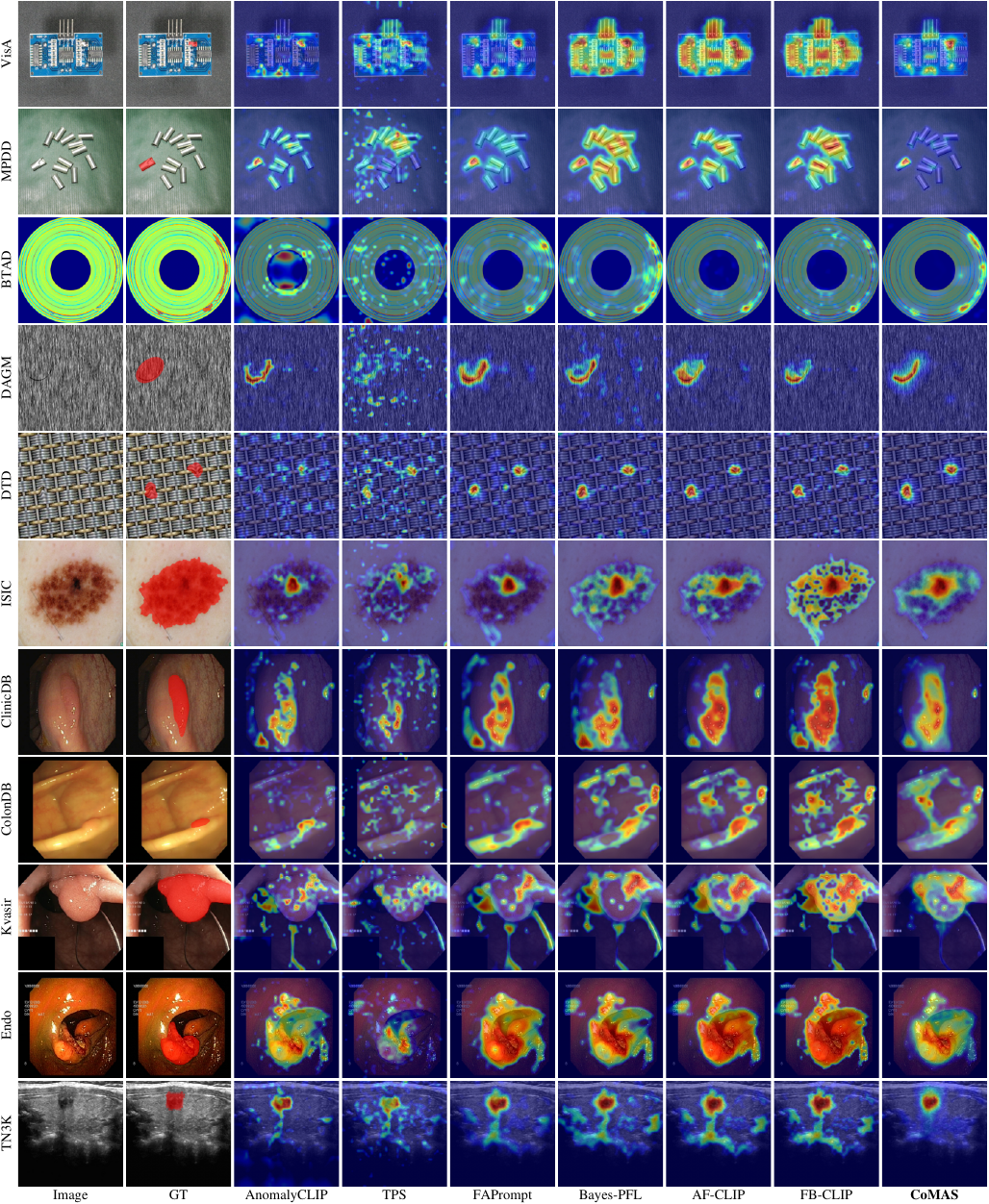}
\vspace{-6pt}
\caption{Anomaly maps on further industrial and medical images from unseen datasets (ground truth in red), as in
Fig.~\ref{fig:supp_compare}.}
\label{fig:supp_compare_med}
\vspace{-6pt}
\end{figure*}

\subsection{Comparison with DINO-Based Methods}
\label{sec:supp_dino}

Table~\ref{tab:supp_dino_full} extends Table~2 of the main paper to every benchmark. Results for SSVP~\citep{fu2026ssvp} and
Crane+~\citep{salehi2025crane} are taken from their papers. AVA-DINO~\citep{aqeel2026anomaly} is reproduced with its
official code and training schedule in our setting, with the MVTec checkpoint selected as in its official evaluation
script.

\subsection{Qualitative Results}
\label{sec:supp_qualitative}

\vspace{2pt}\noindent\textbf{Semantic and structural maps.} Fig.~\ref{fig:supp_streams} extends Fig.~5 of the main paper with two additional images per dataset across seven target datasets. In most
examples, both decoders respond to the defect. False responses appear in background regions for the semantic decoder and along edges and
textures for the structural decoder. Fusion often attenuates these responses.

\vspace{2pt}\noindent\textbf{Comparison with CLIP-based methods.} Figs.~\ref{fig:supp_compare} and~\ref{fig:supp_compare_med}
extend Fig.~4 of the main paper to all eleven pixel-level targets of the MVTec-trained model, with two randomly drawn
anomalous images per dataset. These examples
illustrate more concentrated responses within annotated regions for \method{}, with fewer background activations.

\begin{figure*}[t]
\centering
\includegraphics[width=0.84\textwidth]{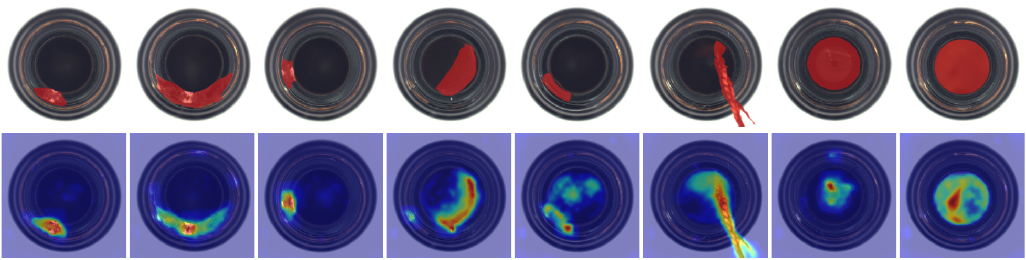}
\vspace{-6pt}
\caption{MVTec \emph{bottle}. Input with ground truth in red (top) and the localization map of \method{} (bottom).}
\label{fig:supp_mvtec_bottle}
\vspace{-8pt}
\end{figure*}

\begin{figure*}[t]
\centering
\includegraphics[width=0.84\textwidth]{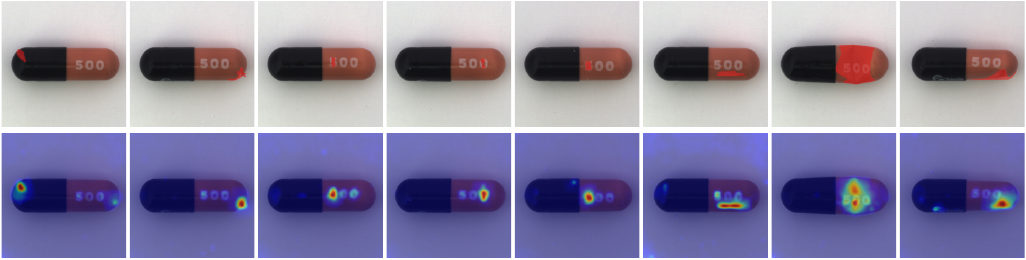}
\vspace{-6pt}
\caption{MVTec \emph{capsule}, as in Fig.~\ref{fig:supp_mvtec_bottle}.}
\label{fig:supp_mvtec_capsule}
\vspace{-8pt}
\end{figure*}

\begin{figure*}[t]
\centering
\includegraphics[width=0.84\textwidth]{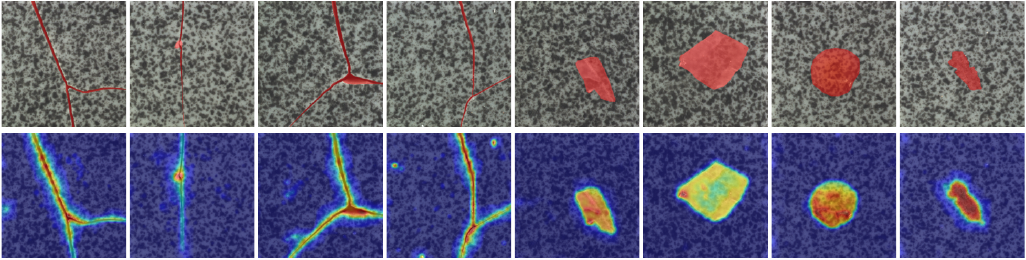}
\vspace{-6pt}
\caption{MVTec \emph{tile}, as in Fig.~\ref{fig:supp_mvtec_bottle}.}
\label{fig:supp_mvtec_tile}
\vspace{-8pt}
\end{figure*}

\begin{figure*}[t]
\centering
\includegraphics[width=0.84\textwidth]{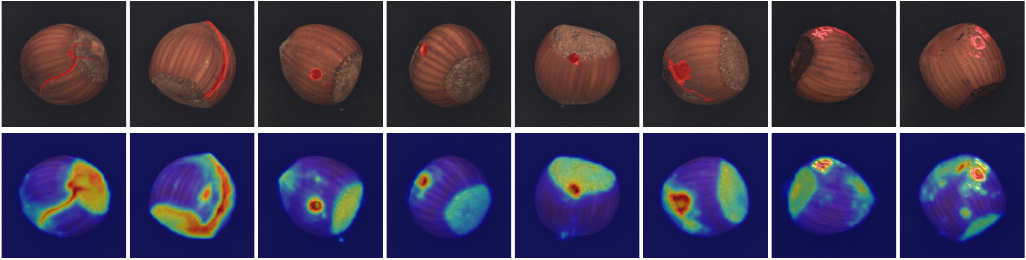}
\vspace{-6pt}
\caption{MVTec \emph{hazelnut}, as in Fig.~\ref{fig:supp_mvtec_bottle}.}
\label{fig:supp_mvtec_hazelnut}
\vspace{-8pt}
\end{figure*}

\begin{figure*}[t]
\centering
\includegraphics[width=0.84\textwidth]{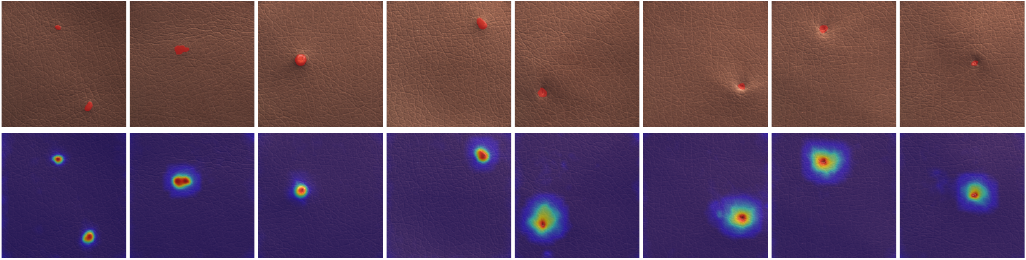}
\vspace{-6pt}
\caption{MVTec \emph{leather}, as in Fig.~\ref{fig:supp_mvtec_bottle}.}
\label{fig:supp_mvtec_leather}
\vspace{-8pt}
\end{figure*}

\begin{figure*}[t]
\centering
\includegraphics[width=0.84\textwidth]{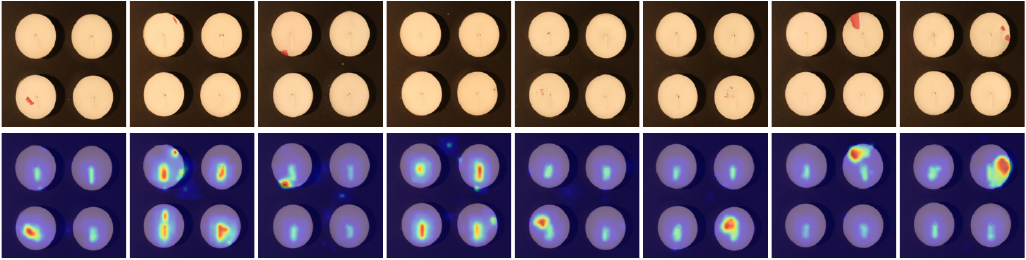}
\vspace{-6pt}
\caption{VisA \emph{candle}, as in Fig.~\ref{fig:supp_mvtec_bottle}.}
\label{fig:supp_visa_candle}
\vspace{-8pt}
\end{figure*}

\begin{figure*}[t]
\centering
\includegraphics[width=0.84\textwidth]{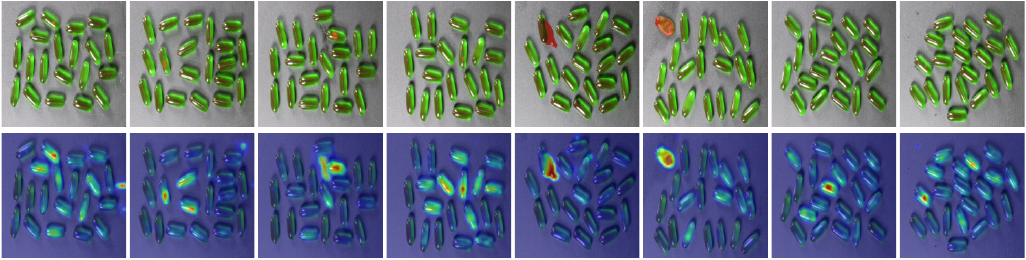}
\vspace{-6pt}
\caption{VisA \emph{capsules}, as in Fig.~\ref{fig:supp_mvtec_bottle}.}
\label{fig:supp_visa_capsules}
\vspace{-8pt}
\end{figure*}

\begin{figure*}[t]
\centering
\includegraphics[width=0.84\textwidth]{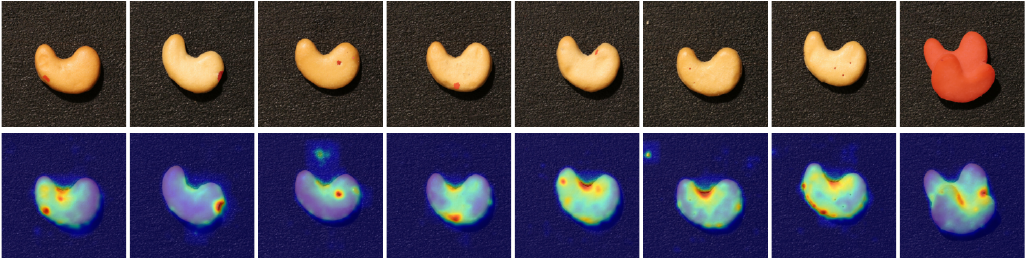}
\vspace{-6pt}
\caption{VisA \emph{cashew}, as in Fig.~\ref{fig:supp_mvtec_bottle}.}
\label{fig:supp_visa_cashew}
\vspace{-8pt}
\end{figure*}

\begin{figure*}[t]
\centering
\includegraphics[width=0.84\textwidth]{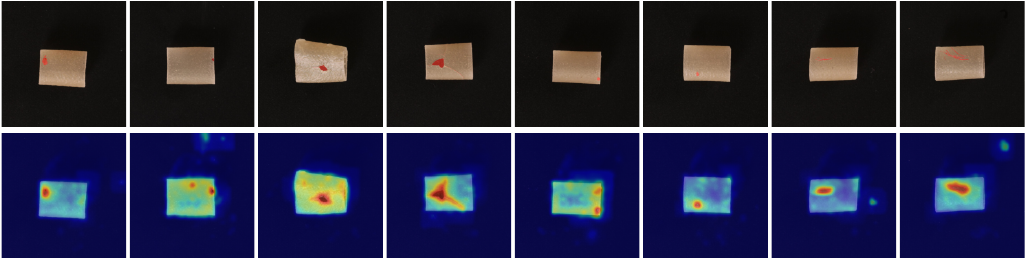}
\vspace{-6pt}
\caption{VisA \emph{pipe\_fryum}, as in Fig.~\ref{fig:supp_mvtec_bottle}.}
\label{fig:supp_visa_pipe_fryum}
\vspace{-8pt}
\end{figure*}

\begin{figure*}[t]
\centering
\includegraphics[width=0.84\textwidth]{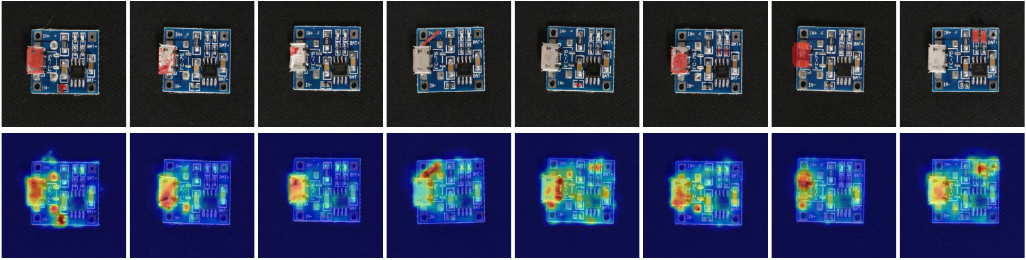}
\vspace{-6pt}
\caption{VisA \emph{pcb4}, as in Fig.~\ref{fig:supp_mvtec_bottle}.}
\label{fig:supp_visa_pcb4}
\vspace{-8pt}
\end{figure*}

\vspace{2pt}\noindent\textbf{More localization results.} Figs.~\ref{fig:supp_mvtec_bottle}--\ref{fig:supp_visa_pcb4} show the final localization maps of \method{} on five
MVTec categories (VisA-trained model, as in Table~1 of the main paper) and on five VisA categories (MVTec-trained
model), with eight anomalous images per category drawn at random.

\section{LLM Usage Statement}
\label{sec:supp_llm}
ChatGPT and Claude were used to assist with manuscript organization, language editing, refinement of technical
explanations, code development, and implementation of experimental components. All research methodologies, code
implementations, experimental results, and scientific claims were carefully reviewed and validated by the authors.

\FloatBarrier

\end{document}